\documentclass[10pt]{article}
\usepackage{cmo_arxiv}
\definecolor{cmolink}{HTML}{98283C}
\definecolor{cmogreen}{HTML}{7E2635}
\definecolor{alecalloutbar}{HTML}{98283C}
\definecolor{alecalloutbg}{HTML}{FBF5F4}
\definecolor{cmoboxbg}{HTML}{FAF1F0}
\hypersetup{pdftitle={CMO-Bench: Measuring Marketing Judgment of AI Agents Across the Digital Campaign Lifecycle},pdfauthor={Guanyun Zou, Fei Ye, Tianyi Zhang, Zeming Liu, Jianghao Lin, Quanming Yao, Yangqiu Song, Jiajun Li, Huan Zhao},bookmarksnumbered=true}
\newcommand{\paperfigure}[4][!ht]{%
  \begin{figure}[#1]
  \centering\includegraphics[width=\linewidth]{figures/#2.pdf}
  \caption{#3}\label{#4}
  \end{figure}}
\begin{document}
\cmoheaderlogos{%
  \makebox[\linewidth]{%
    \href{https://www.noumena.com.cn/}{\raisebox{-0.5\height}{\includegraphics[height=15.5pt]{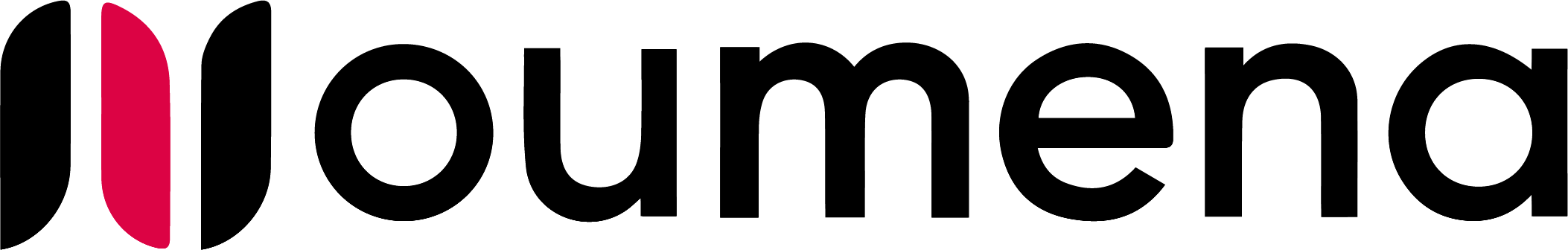}}}%
    \hfill
    \raisebox{-0.5\height}{\includegraphics[height=22pt]{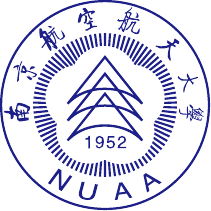}}%
    \hspace{6.5pt}%
    \raisebox{-0.5\height}{\includegraphics[height=22pt]{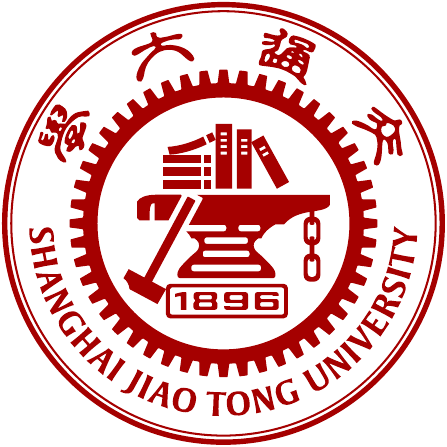}}%
    \hspace{6.5pt}%
    \raisebox{-0.5\height}{\includegraphics[height=22pt]{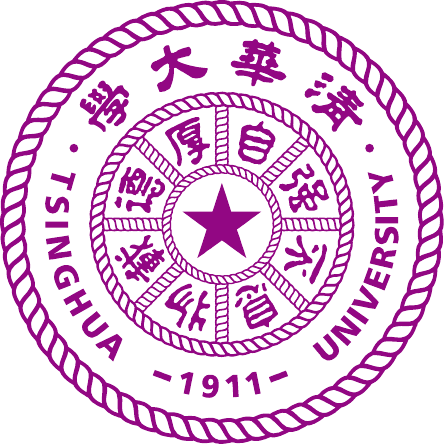}}%
    \hspace{6.5pt}%
    \raisebox{-0.5\height}{\includegraphics[height=21pt]{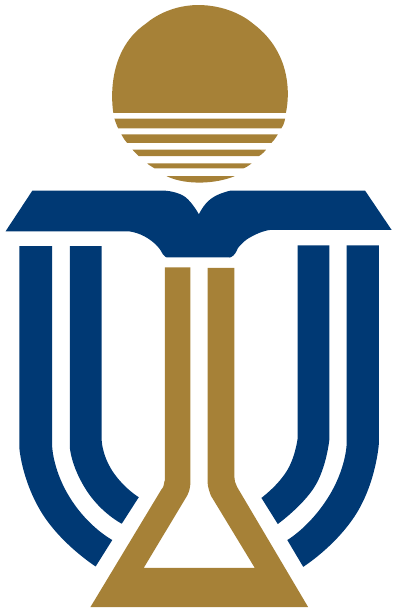}}%
  }%
}
\cmotitlelinks{%
  \cmolinkitem[-0.14ex]{https://marketinglastexam.ai/}{0.96em}{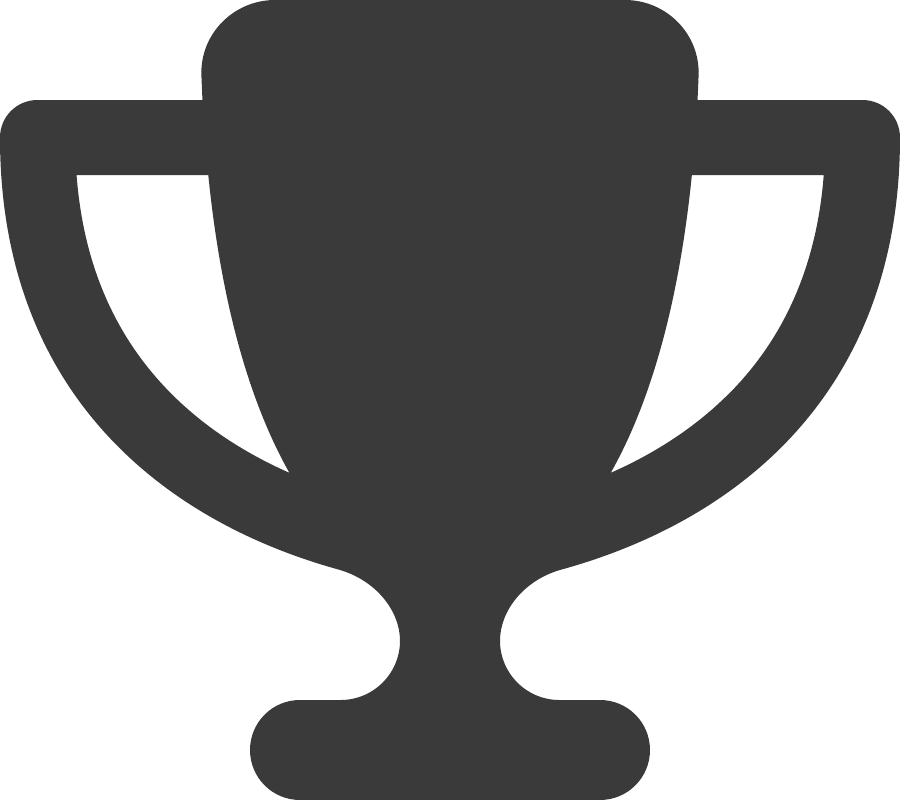}{Leaderboard}%
  \cmolinksep
  \cmolinkitem[-0.16ex]{https://github.com/Noumena-Marketing-AI/noumena-evaluation}{1.02em}{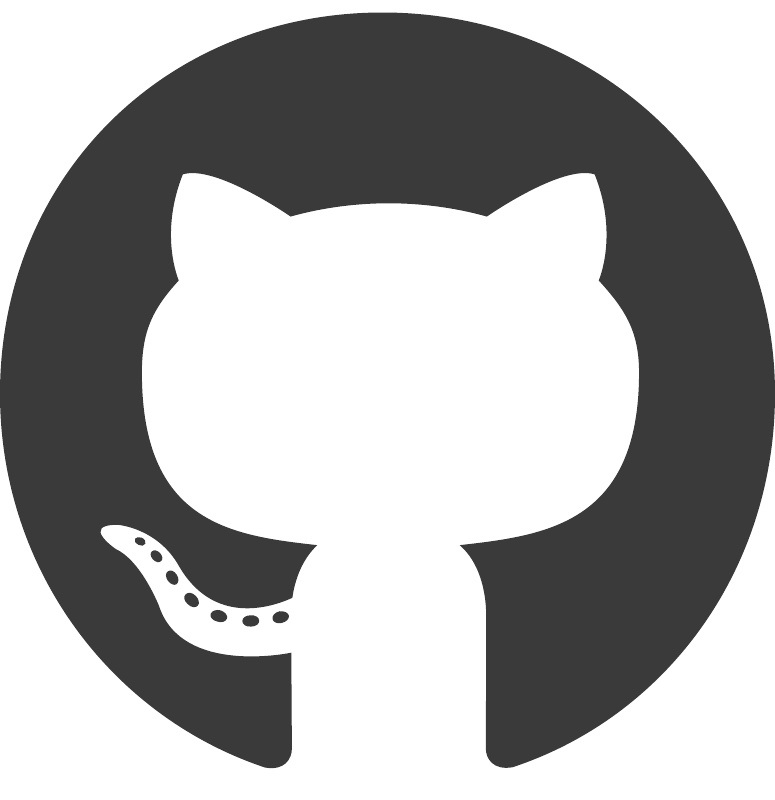}{GitHub}%
  \cmolinksep
  \cmolinkitem[-0.19ex]{https://huggingface.co/datasets/Noumena-AI/CMO-Bench}{1.08em}{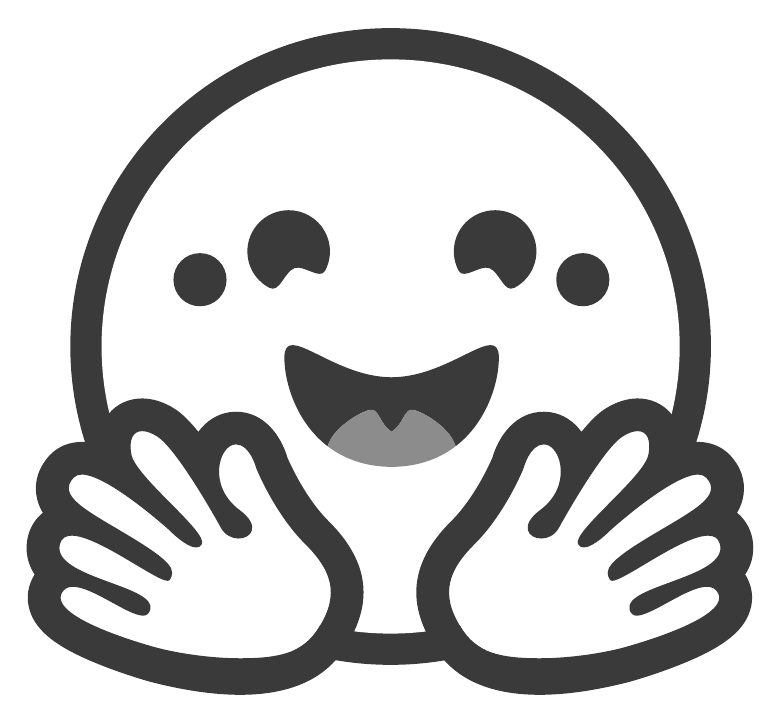}{HuggingFace}%
}
\cmomaketitle
  {CMO-Bench: Measuring Marketing Judgment of\\AI Agents Across the Digital Campaign Lifecycle}
  {\textbf{Guanyun Zou}$^{1,*}$\quad \textbf{Fei Ye}$^{2,*}$\quad \textbf{Tianyi Zhang}$^{3,*}$\quad \textbf{Zeming Liu}$^{4}$\quad \textbf{Jianghao Lin}$^{2}$\\[2pt]
   \textbf{Quanming Yao}$^{3}$\quad \textbf{Yangqiu Song}$^{5}$\quad \textbf{Jiajun Li}$^{4}$\quad \textbf{Huan Zhao}$^{4}$}
  {$^{1}$Nanjing University of Aeronautics and Astronautics\quad $^{2}$Shanghai Jiao Tong University\\[1.5pt]
   $^{3}$Tsinghua University\quad $^{4}$Noumena AI\quad $^{5}$The Hong Kong University of Science and Technology}
  {\textbf{Data Contributors}\\[1.5pt]
   Noumena Expert Group, Yuying Cui, Dafei Wang, Mingyang Zhou, Yuxuan Sun, Yuan Gao, Shuhuai Li}
\makeatletter
\begingroup
\def\@thefnmark{*}%
\@footnotetext{Equal contribution. Work done during internships at Noumena AI.}%
\endgroup
\makeatother
\begin{abstract}
\parfillskip=0pt plus 0.45\linewidth
Frontier AI agents perform strongly on coding and reasoning benchmarks, yet these advances have not produced reliable decision-making in economically consequential workflows such as digital marketing. We argue that this disconnect reflects a core evaluation gap: existing benchmarks reward closed-form answers or surface file completion rather than professional judgment under coupled budget, channel and compliance constraints. This paper introduces \textbf{CMO-Bench}, a benchmark designed to evaluate AI agents on decision-time marketing judgment across the full digital campaign lifecycle. Developed with senior marketing practitioners and grounded in the IAB Digital Media Buying and Planning Certification, CMO-Bench organizes 160 tasks across six work domains and three campaign stages. Tasks place agents in sanitized offline workspaces with post-hoc outcomes sealed out, while evaluation decouples file-delivery gates from 3,352 evidence-anchored binary criteria that credit valid alternatives. Current results expose a sharp execution--judgment chasm: across 13 frontier systems, agents pass file-delivery gates on 99.4\% of attempts, yet mean scores span only 0.1272 to 0.2257 against a 0.9913 expert reference mean. Beyond ranking frontier systems, CMO-Bench provides a diagnostic instrument for closing the gap between fluent deliverable generation and commercially sound decision-making.
\end{abstract}

\vspace{-9pt}
\section{Introduction}
\label{sec:introduction}

Before launch, a chief marketing officer (CMO) uses a media plan to allocate budget; during a campaign, live reports guide spending shifts; afterward, reviews assess attributable outcomes. Labor-market studies place marketing strategy and campaign planning among the high-value knowledge occupations most exposed to AI assistance~\citep{eloundou2024gpts,shao2025workbank}. On the surface, frontier agents appear capable: across 2,080 offline runs on realistic marketing briefs, systems deliver readable slide decks, plans and spreadsheets on 99.4\% of attempts, with zero-score submissions matching positive runs in length. Under expert verification, however, system means collapse to 0.1272--0.2257 against a $\ge 0.90$ practitioner Oracle bar, exposing a sharp execution--judgment chasm between completing files and making sound commercial recommendations.

At the core of this gap lies \emph{marketing judgment} across the full campaign lifecycle, governed by three coupled properties: explicit trade-offs under binding budget, channel and regulatory constraints where multiple viable allocations exist; grounded attention allocation across cluttered multi-file workspaces to reconcile financial tables, approval rules and audience signals; and commitment under decision-time unobservability before sales materialize. Existing benchmarks leave this construct unmeasured: coding and exam suites~\citep{jimenez2024swebench,phan2026hle} verify unique closed-form answers, cross-occupation suites~\citep{patwardhan2026gdpval,li2026jobbench,mazeika2025rli,sun2026agentslastexam} average across dozens of jobs without isolating coupled campaign stages or non-Western platform norms, and prior marketing suites target narrow slices like creator lists, ad analysis or site fixes~\citep{chen2025xbench,hu2026adbench,balaji2026brand}.

\begin{alecallout}
\textbf{Core Question.}\enspace To what extent can AI agents exercise professional judgment when making marketing decisions under uncertainty, and how can that judgment be assessed directly from their deliverables?
\end{alecallout}

We developed CMO-Bench\footnote{All tasks, workspace files, and reference deliverables are authored by domain practitioners from real-world marketing scenarios and sanitized for benchmarking; no confidential client data, business secrets, or NDA-protected assets are included.} with senior practitioners to measure marketing judgment directly, drawing on the IAB Digital Media Buying and Planning Certification (DBPC) blueprint~\citep{iab_dbpc}. Its 160 tasks span the full campaign lifecycle (pre-campaign, in-campaign and post-campaign) across six work domains and Chinese, international and cross-platform ecosystems. Each task is reconstructed backward from a completed deliverable with post-hoc outcomes sealed out, limiting agents to decision-time information in offline workspaces (2,106 files across 14 formats) and pairing minimal delivery gates with 3,352 equal-weight binary criteria that check documentary evidence while crediting valid alternatives.

\paperfigure[!t]{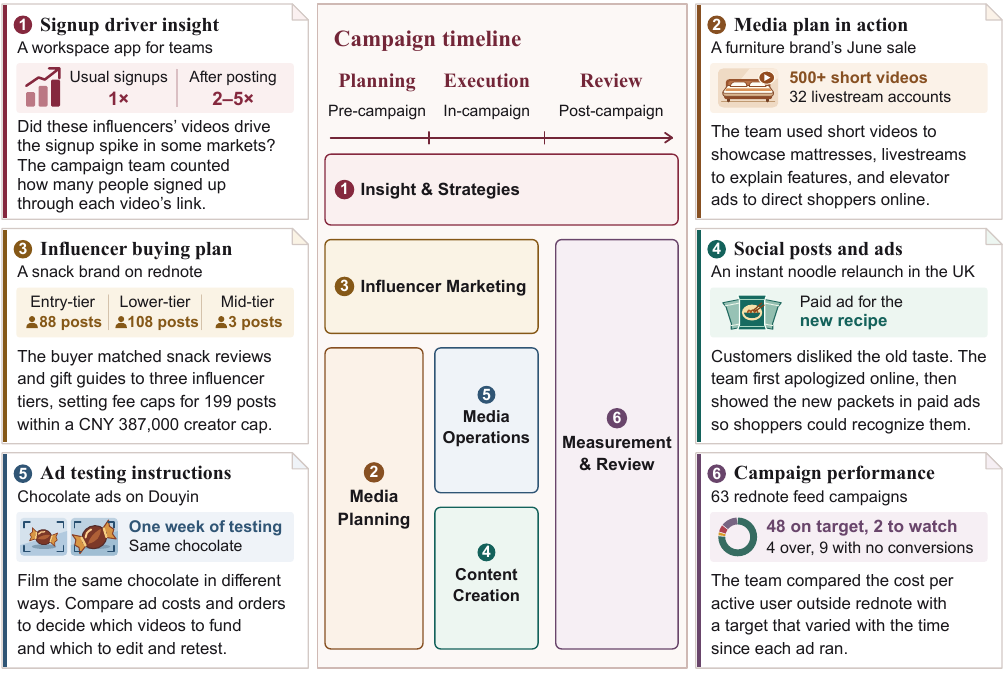}{Anonymized examples from six expert deliverables. The numbers link each example to a marketing domain. The bands show when each domain is active during a campaign. Product images are illustrations.}{fig:tree}

Figure~\ref{fig:tree} illustrates how the evidence behind a marketing decision changes over the campaign lifecycle. Before launch, a snack brand with a CNY~1 million campaign budget on rednote allocated CNY~387,000 to 199 posts across three influencer tiers, matching snack reviews and gift guides to tier-specific fee caps. On the same brief, Kimi-K3.1-pro~\citep{moonshot2026kimi31pro} proposed 24 mid-tier posts and directed 70\% of spending to paid feed and search ads; evaluating either proposal requires knowing how promoted posts are selected and how much budget remains after creator fees. During a campaign, live decisions turn on early delivery signals, such as comparing spend and orders across angles in a one-week Douyin chocolate test to fund or re-edit videos. After a campaign, reviews must account for conversion lag and distinguish attribution from causation. Across 63 rednote feed campaigns, off-platform active-user costs had to be judged against time-varying targets; likewise, when workspace-app signups rose two- to five-fold after influencer videos, per-video tracking links counted registrations by source but could not establish how many users would have signed up anyway.

Section~\ref{sec:related} examines how existing benchmarks assess task execution, professional deliverables, and marketing decisions. The paper makes three contributions to the evaluation of marketing judgment.
\begin{itemize}[leftmargin=1.35em, itemsep=2pt, topsep=2.5pt, parsep=0pt]
\item \textbf{A benchmark for judgment across the campaign lifecycle.} Section~\ref{sec:benchmark} introduces 160 practitioner-authored tasks spanning six domains and three campaign stages, with post-hoc outcomes sealed out of 2,106 sanitized workspace files. Minimal delivery gates pair with 3,352 evidence-anchored binary criteria that credit valid alternatives and reach a median item--rest discrimination of 0.352 across independent frontier systems.
\item \textbf{Empirical quantification of the execution--judgment chasm.} Section~\ref{sec:experiments} evaluates 13 frontier model--harness systems over 2,080 offline runs. Agents pass file-delivery checks on 99.4\% of attempts, yet mean scores range from 0.1272 up to 0.2257 on Gemini-4-Carbon. Commercial judgment deficits account for 90.9\% of all 36,402 missed checks: quantitative tie-out errors make up 34.0\%, operational omissions 33.3\% and strategic gaps 23.7\%.
\item \textbf{Capability diagnostics across ecosystems, compliance and cost.} Section~\ref{sec:experiments} further shows a 5.2-point drop on Chinese and cross-platform briefs and lower accuracy on workspaces with 15 or more files. The remaining 9.1\% of misses split between 6.1\% delivery or compliance defects and 3.0\% over-conservative refusals. On the API cost--performance frontier, Qwen4-Max reaches 0.1792 at \$69 and outperforms models costing four times as much.
\end{itemize}

\section{Related Work}
\label{sec:related}

The benchmarks reviewed here address three progressively narrower questions. Interactive benchmarks test whether agents can complete tasks using software. Workplace benchmarks assess whether their work meets professional standards across occupations. Marketing and commercial benchmarks focus on specific decisions, such as which influencers to recommend for a campaign. Table~\ref{tab:related} compares workplace and marketing benchmarks across six dimensions.

\begin{table}[!ht]
\centering
\caption{Comparison of workplace and marketing benchmarks. \textcolor[HTML]{2A6F4E}{\textbf{\checkmark}}~Supported \enspace $\cdot$ \enspace \textcolor[HTML]{9CA3AF}{\textbf{$\times$}}~Not covered \enspace $\cdot$ \enspace \textcolor[HTML]{B4690E}{\textbf{$\triangle$}}~Partial coverage.}\label{tab:related}
{\fontsize{8.8}{11.4}\selectfont\renewcommand{\arraystretch}{1.28}\setlength{\tabcolsep}{4.2pt}
\newcommand{\tyes}{\textcolor[HTML]{2A6F4E}{\textbf{\checkmark}}}
\newcommand{\tpart}{\textcolor[HTML]{B4690E}{\textbf{$\triangle$}}}
\newcommand{\tno}{\textcolor[HTML]{9CA3AF}{\textbf{$\times$}}}
\begin{tabularx}{\linewidth}{@{}l>{\hsize=1.02\hsize\centering\arraybackslash}X>{\hsize=0.80\hsize\centering\arraybackslash}X>{\hsize=1.00\hsize\centering\arraybackslash}X>{\hsize=1.00\hsize\centering\arraybackslash}X>{\hsize=1.26\hsize\centering\arraybackslash}X>{\hsize=0.92\hsize\centering\arraybackslash}X@{}}
\toprule
\textbf{Benchmark} & \textbf{\shortstack{Marketing-\\Dedicated}} & \textbf{\shortstack{Full\\Lifecycle}} & \textbf{\shortstack{Realistic\\Workspace}} & \textbf{\shortstack{Deliverable\\Artifact}} & \textbf{\shortstack{Expert-Grounded\\Rubric}} & \textbf{\shortstack{Reported\\Scale}} \\
\midrule
\multicolumn{7}{@{}l}{\textit{\textcolor{cmoslate}{Cross-occupation workplace benchmarks}}} \\
GDPval~\citep{patwardhan2026gdpval} & \tno & \tno & \tyes & \tyes & \tyes & 220 tasks \\
JobBench~\citep{li2026jobbench} & \tno & \tno & \tyes & \tyes & \tyes & 130 tasks \\
\midrule
\multicolumn{7}{@{}l}{\textit{\textcolor{cmoslate}{Marketing-specific benchmarks}}} \\
xbench Marketing~\citep{chen2025xbench} & \tyes & \tno & \tpart & \tyes & \tpart & 50 briefs \\
AD-Bench~\citep{hu2026adbench} & \tyes & \tno & \tyes & \tno & \tpart & 225 cases \\
Marketing-Bench~\citep{balaji2026brand} & \tyes & \tno & \tyes & \tyes & \tyes & 424 issues \\
\midrule
\rowcolor{cmoboxbg}\textbf{CMO-Bench (Ours)} & \tyes & \tyes & \tyes & \tyes & \tyes & \textbf{160 tasks} \\
\bottomrule
\end{tabularx}}
\end{table}

\paragraph{Interactive agent benchmarks.}
Humanity's Last Exam tests advanced knowledge and reasoning across disciplines~\citep{phan2026hle}. Interactive benchmarks examine how agents use software to complete multi-step tasks. SWE-bench runs repository tests on proposed code changes~\citep{jimenez2024swebench}, OSWorld evaluates desktop tasks~\citep{xie2024osworld}, and WebArena and WorkArena target web applications and enterprise workflows~\citep{zhou2024webarena,drouin2024workarena}. In $\tau$-bench, agents interact with users under domain-specific policies~\citep{yao2025taubench}, while ATRBench tests whether long-lived agents proactively elicit unspoken user preferences for later sessions~\citep{wu2026ask}. Terminal-Bench evaluates command-line tasks~\citep{merrill2026terminalbench}. Checking whether an agent entered a specified budget is straightforward. Assessing whether it allocated that budget wisely requires evidence for its choices.

\paragraph{Cross-occupation workplace benchmarks.}
GDPval spans 44 occupations. Its Gold subset includes \href{https://huggingface.co/datasets/openai/gdpval}{scoring rubrics} for 220 of the full set's 1,320 tasks. Experts compared human and model deliverables without knowing who produced each one~\citep{patwardhan2026gdpval}. JobBench draws on workers' delegation preferences~\citep{shao2025workbank} across 35 occupations and grades submitted files using linked binary criteria~\citep{li2026jobbench}. Its main leaderboard covers 65 tasks, with another 65 easier tasks for comparison. Other benchmarks examine freelance projects~\citep{mazeika2025rli}, extended workflows~\citep{sun2026agentslastexam}, high-value professional deliverables~\citep{liu2026onemillion}, simulated companies~\citep{xu2025theagentcompany}, and legal and financial reasoning~\citep{akyurek2026prbench}. Scores averaged across occupations can obscure differences between marketing skills such as selecting influencers and negotiating their fees.

\paragraph{Marketing and commercial benchmarks.}
In xbench Marketing, agents recommend influencers for an advertiser. They receive a brief and search the web for candidates, assembling their own evidence about each influencer. A model infers scoring criteria from the brief and the profiles of influencers the client actually selected~\citep{chen2025xbench}. AD-Bench gives agents access to advertising tools for 225 queries. It checks the final answer and compares tool calls with expert trajectories. An agent can reach the correct answer by another route and still miss credit for following the expert's procedure~\citep{hu2026adbench}. In Marketing-Bench, agents inspect website snapshots and submit audit findings with proposed fixes. An expert-reviewed key covers 424 issues across 11 sites~\citep{balaji2026brand}. Adjacent commercial benchmarks examine customer relationship management in CRMArena-Pro~\citep{huang2026crmarenapro} and business strategy in simulated markets in CEO-Bench~\citep{chen2026ceobench}, while production marketing-agent deployments likewise show that fixed pipelines falter as campaign context shifts, motivating modular domain skills~\citep{noumena2025skill}.

\vspace{0.55\baselineskip}
A marketing benchmark should test how decisions change as evidence accumulates. Teams use forecasts to plan spending, early results to adjust it, and campaign records to assess outcomes. A realistic workspace lets reviewers trace decisions in the deliverable back to the source files. For example, reviewers can check that each price in a media plan matches the quote and that the total stays within the approved budget. Expert criteria identify which constraints apply and where different choices are defensible. Since one audit can yield many findings, reporting the number of distinct assignments clarifies the scope of the evaluation. Section~\ref{sec:benchmark} describes how CMO-Bench applies these principles to 160 tasks across six marketing domains.

\clearpage
\section{The CMO-Bench Benchmark}
\label{sec:benchmark}

\subsection{Benchmark Scope}
\label{sec:principles}
\label{sec:domains}
Grounded in construct-validity principles for language model evaluation~\citep{bean2025measuring}, CMO-Bench evaluates the \emph{marketing judgment} reflected in decisions made before, during and after a campaign rather than formatting fluency or workspace copying. Across real campaigns, marketing judgment rests on three coupled capabilities: making explicit trade-offs under binding budget, channel and compliance constraints where multiple viable plans exist; allocating attention across heterogeneous multi-file workspaces to reconcile quantitative and operational signals; and committing to defensible plans at decision time before market outcomes materialize. Three task-design commitments operationalize this construct: every task starts from a completed practitioner reference deliverable at a fixed decision cutoff so post-hoc outcomes remain sealed out, every workspace preserves sanitized multi-format files without structural simplification, and verification decouples minimal file-delivery checks from evidence-anchored criteria that credit valid alternative strategies.

\begin{figure}[!ht]
\centering
\includegraphics[width=0.95\linewidth]{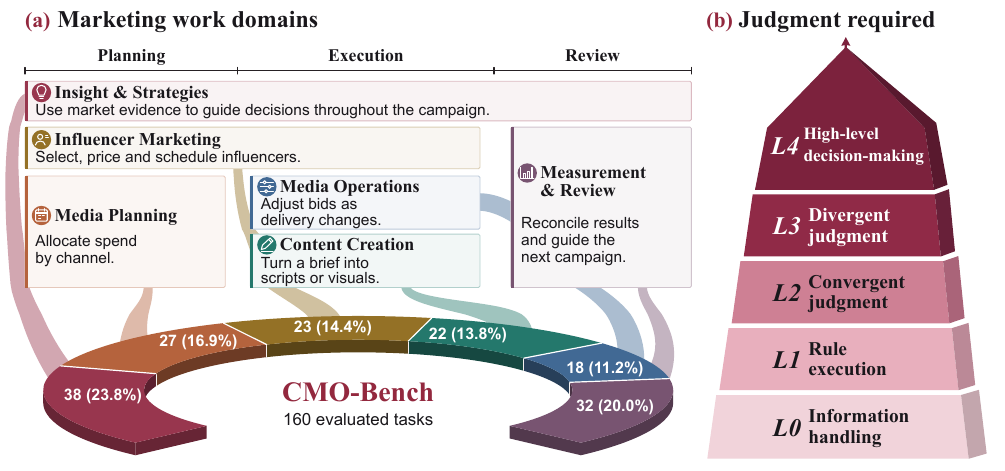}
\caption{Marketing work domains and levels of judgment. The bands show when each domain participates across a live campaign, while each matching ring sector gives the count and share of the 160 evaluated tasks assigned to that primary domain. The pyramid orders the levels by the independent judgment required, from information handling at L0 to high-level decision-making at L4.}\label{fig:levels}
\end{figure}

We classify each of the 160 tasks by when the team makes a decision (planning, execution or review) and what work it involves, drawing on the IAB Digital Media Buying and Planning Certification blueprint~\citep{iab_dbpc} and practitioner workflows for influencer marketing and content creation (Figure~\ref{fig:levels}(a), Table~\ref{tab:key-stats}). Covering the full campaign lifecycle is essential because upstream positioning, creator or media execution and post-campaign attribution constrain one another across platforms. Figure~\ref{fig:levels}(b) pairs these domains with a five-level judgment hierarchy guiding task sourcing: lower tiers cover multi-file information handling (L0) and rule execution (L1), whereas CMO-Bench focuses on convergent cross-file reconciliation (L2), divergent strategic trade-offs (L3) and high-level allocation (L4).

\subsection{Task Formalization}
\label{sec:formalization}
While domain activity can span phases (Figures~\ref{fig:tree} and~\ref{fig:levels}(a)), we index $\mathcal{B} = \{(t, p_t, d_t)\}_{t=1}^{160}$ by primary cutoff stage $p_t \in \{\text{Pre}, \text{In}, \text{Post}\}$ and primary work domain $d_t \in \mathcal{D}$. As Table~\ref{tab:key-stats} shows, Insight \& Strategies and Media Planning anchor pre-campaign commitment, Measurement \& Review anchors post-campaign attribution, and Influencer Marketing, Content Creation and Media Operations span execution across 80 China single-platform, 50 international single-platform and 30 cross-platform tasks. Every task contributes 20 to 24 equal-weight binary criteria, totaling 3,352 checks in Table~\ref{tab:key-stats}.

\begin{table}[!t]
\centering
\footnotesize
\setlength{\tabcolsep}{4.5pt}
\renewcommand{\arraystretch}{1.18}
\caption{Distribution of tasks and binary criteria across the six work domains, three campaign stages and social media platforms of CMO-Bench. Other International spans ten platforms led by X, Shopee, TikTok, LinkedIn and BVOD/CTV.}\label{tab:key-stats}
\begin{tabularx}{\linewidth}{@{}>{\raggedright\arraybackslash}X l rr c >{\raggedright\arraybackslash}X rrr@{}}
\toprule
\textbf{Work Domain} & \textbf{Stage} & \textbf{Tasks} & \textbf{Criteria} & & \textbf{Social Platform} & \textbf{Tasks} & \textbf{Share} & \textbf{Criteria} \\
\cmidrule(r){1-4}\cmidrule(l){6-9}
Insight \& Strategies & Pre & 38 & 802 & & rednote & 49 & 30.6\% & 1{,}027 \\
Media Planning & Pre & 27 & 571 & & Douyin & 31 & 19.4\% & 654 \\
Influencer Marketing & Pre / In / Post & 23 & 481 & & YouTube & 15 & 9.4\% & 308 \\
Content Creation & Pre / In & 22 & 458 & & Meta & 12 & 7.5\% & 260 \\
Media Operations & In / Post & 18 & 377 & & Other International & 23 & 14.4\% & 472 \\
Measurement \& Review & Post & 32 & 663 & & Cross-Platform & 30 & 18.8\% & 631 \\
\cmidrule(r){1-4}\cmidrule(l){6-9}
\rowcolor{cmoboxbg}
\textbf{Total} & \textbf{94 / 31 / 35} & \textbf{160} & \textbf{3{,}352} & \cellcolor{white} & \textbf{Total} & \textbf{160} & \textbf{100\%} & \textbf{3{,}352} \\
\bottomrule
\end{tabularx}
\end{table}

Each task is compiled backward from a practitioner reference triple $(\mathcal{Y}_t^{\star}, \mathcal{W}_t, \mathcal{R}_t)$ comprising a completed reference deliverable $\mathcal{Y}_t^{\star}$, the sanitized workspace $\mathcal{W}_t$ available at decision cutoff $\tau_t$, and deontic expert scoring guidance $\mathcal{R}_t = (\mathcal{R}_t^{\text{must}}, \mathcal{R}_t^{\text{opt}}, \mathcal{R}_t^{\text{forb}})$ separating mandatory requirements, valid alternatives and disqualifying errors or fabrications. Compilation packages each task into an offline Harbor container~\citep{merrill2026terminalbench} split into an agent-visible decision state $x_t = (b_t, \mathcal{W}_t, \tau_t)$ enforcing decision-time unobservability and a hidden evaluation stack $h_t = (\mathcal{Y}_t^{\star}, \mathcal{G}_t, \mathcal{C}_t)$ sealed under \texttt{no-network} isolation. Every binary criterion $c \in \mathcal{C}_t$ compiles into a four-tuple contract $c = (a_c, \phi_c^+, \phi_c^-, \mathcal{A}_c)$ testing marketing judgment directly: documentary anchor $a_c \subset \mathcal{W}_t$ checks cross-file reconciliation, mandatory and forbidden rules define pass and fail boundaries $(\phi_c^+, \phi_c^-)$, and optional guidance forms the alternative-credit clause $\mathcal{A}_c$ for constraint-respecting choices:
\begin{equation}
  (\mathcal{Y}_t^{\star}, \mathcal{W}_t, \mathcal{R}_t)
  \;\xrightarrow{\;\text{compile}\;}\;
  (x_t, h_t),
  \qquad
  x_t
  \;\xrightarrow{\;\text{offline }\pi_m\;}\;
  \hat{\mathcal{Y}}_{mt}
  \;\xrightarrow{\;\mathcal{V}(\cdot;\,h_t)\;}\;
  s_{mt} \in [0, 1].
  \label{eq:protocol}
\end{equation}

Given a submitted deliverable set $\hat{\mathcal{Y}}_{mt}$, a unified verifier parses submitted spreadsheets, documents, slide decks and visual assets, combining minimal deterministic delivery gates $\mathcal{G}_t$ with LLM-as-a-judge rubric verification~\citep{hashemi2024llmrubric,chen2024mllmjudge}:
\begin{equation}
  s_{mt} = \mathbb{I}\!\left[\bigwedge_{g \in \mathcal{G}_t} g(\hat{\mathcal{Y}}_{mt}) = 1\right]
  \cdot \frac{1}{|\mathcal{C}_t|} \sum_{c \in \mathcal{C}_t} v_c(\hat{\mathcal{Y}}_{mt};\, h_t)
  \;\in [0, 1],
  \label{eq:task-score}
\end{equation}
where $\mathcal{G}_t$ checks only file existence and parseable readability, and $v_c \in \{0,1\}$ is the evidence-grounded verdict on contract $c$ without short-circuiting $\mathcal{Y}_t^{\star}$. Every passing verdict requires a verbatim supporting excerpt from the submission, denying credit to non-committal boilerplate. Restricting zero-out gates to basic delivery isolates the execution--judgment chasm cleanly, preventing surface layout differences from confounding commercial judgment scores~\citep{bean2025measuring}.

\subsection{Collaborative Construction}
\label{sec:construction}
\begin{figure}[!t]
\centering
\includegraphics[width=\linewidth]{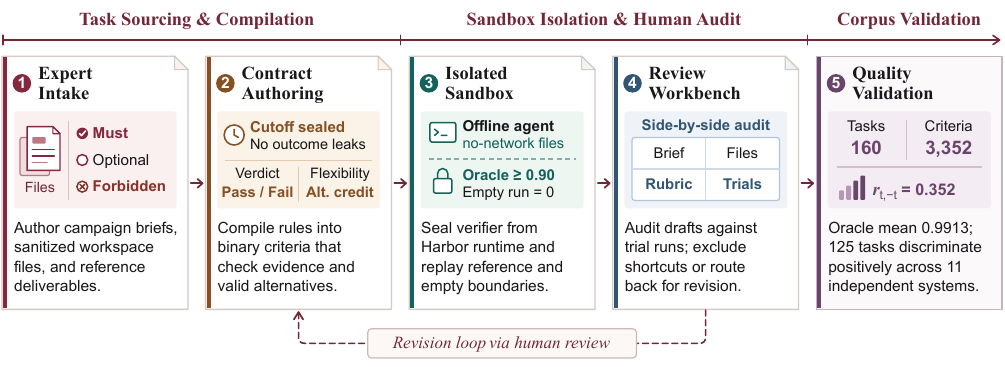}
\caption{Five-stage expert and agent collaborative construction pipeline of CMO-Bench. Senior practitioners supply deliverables, upstream files and deontic scoring guidance; authors and authoring agents compile isolated Harbor contracts; human reviewers audit drafts alongside blind trial outputs in a workbench before final construct validation.}\label{fig:construction}
\end{figure}

Tasks testing L2--L4 marketing judgment cannot be crowdsourced from lay annotators or synthesized from templates because realistic trade-offs depend on concrete budget ledgers, platform rules and campaign history. Adapting the expert-driven protocol of Agents' Last Exam~\citep{sun2026agentslastexam} to human--agent collaboration, CMO-Bench converts completed campaigns into reproducible tasks across five stages (Figure~\ref{fig:construction}). In Stage~1, senior specialists author budget-bearing campaign scenarios, sanitized workspace files, and reference deliverables alongside explicit \texttt{must}, \texttt{optional} and \texttt{forbidden} scoring rationales in an intake database, where 190 of 193 curated records supply structured deontic annotations. In Stage~2, task authors work with authoring agents to reconstruct a concise decision-time brief $b_t$ stating objectives, constraints and target formats, purge post-hoc outcome hints from $\mathcal{W}_t$, and compile deontic guidance into four-tuple binary contracts $\mathcal{C}_t$.

In Stage~3, each task is packaged inside an offline Harbor container with the evaluation stack sealed from the agent, clearing automated schema checks alongside live boundary replay on both the practitioner reference deliverable (the $\ge 0.90$ Oracle bar) and an empty submission. In Stage~4, domain reviewers audit every task inside an internal workbench displaying the brief, workspace files, binary contracts, reference deliverable and blind trial outputs side by side. This audit loop surfaces ambiguous constraints, hindsight leaks and workspace-copying shortcuts, routing drafts back to Stage~2 for revision; candidates solvable by trivial scripting or unable to separate substantive marketing judgment from fluent paraphrasing are excluded rather than patched, and rubrics are never tuned on leaderboard scores or model trajectories.

\subsection{Quality Validation}
\label{sec:quality}
In Stage~5 of Figure~\ref{fig:construction}, practitioner reference deliverables define the Oracle ceiling, scoring at least 0.90 and averaging 0.9913 across all 160 tasks while every empty submission scores zero.

In a media planning task, agents allocate a fixed budget across advertising channels. The analysis tests whether systems that score higher on other tasks also produce stronger media plans. For each task $t$, \emph{item--rest discrimination} is the correlation across systems between their scores $s_{\cdot,t}$ on that task and their mean scores $\bar{s}_{\cdot,-t}$ on the remaining 159 tasks~\citep{bean2025measuring,reuel2024betterbench}:
\begin{equation}
  r_{t,-t} = \operatorname{Corr}(s_{\cdot,t},\; \bar{s}_{\cdot,-t}).
  \label{eq:discrimination}
\end{equation}

The subscript $-t$ excludes task $t$ from the rest-of-benchmark average so a task does not inflate its own benchmark correlation. To keep task construction separate from validation, $r_{t,-t}$ is computed over the 11 of our 13 evaluated systems (Section~\ref{sec:setup}) that played no role in task authoring or automated rubric judging.

A positive correlation indicates that systems performing stronger elsewhere also score higher on task $t$. Of the 160 tasks, 125 (78.1\%) show positive discrimination, reaching a median item--rest discrimination of 0.352 alongside Cronbach's $\alpha = 0.945$ across all runs (Appendix~\ref{app:psychometrics}). Within-system correlation between task scores and token use stays near zero (median $r = 0.038$), confirming that scores measure marketing judgment rather than output length.

\section{Experiments}
\label{sec:experiments}

\subsection{Experimental Setup}
\label{sec:setup}
\label{sec:score}
We evaluate 13 frontier model--harness systems across all 160 anchored tasks from Section~\ref{sec:benchmark}, producing 2,080 offline runs under the protocol in Table~\ref{tab:setup}. Each configuration pairs a foundation model with one of four production agent harnesses~\citep{yang2024sweagent} that provide shell execution, multi-file editing and workspace search inside an isolated Harbor container. On Pi, multimodal models additionally receive compressed image inputs to inspect rendered slide decks, charts and ad creatives directly.

Every system executes one retained rollout per task at high reasoning effort where supported. Container or transport interruptions trigger clean retries, whereas completed runs leaving the output directory empty score zero. From the gated score $s_{mt}\in[0,1]$ in Eq.~\eqref{eq:task-score}, accuracy over any subset $\mathcal{T}\subseteq\mathcal{B}$ is the unweighted macro-average $S_m(\mathcal{T}) = |\mathcal{T}|^{-1}\sum_{t\in\mathcal{T}} s_{mt}$. All 13 systems run against locked task and verifier containers, with full-suite API spend tallied from uncached input, cached read and output tokens across all 160 tasks at published provider list prices.

\begin{table}[!ht]
\centering
\caption{Experimental setup across agent harnesses, offline runtime isolation and rubric verification.}\label{tab:setup}
{\small\setlength{\tabcolsep}{4.5pt}\renewcommand{\arraystretch}{1.15}
\begin{tabularx}{\linewidth}{@{}ll>{\raggedright\arraybackslash}Xr@{}}
\toprule
\textbf{Harness} & \textbf{Version} & \textbf{Evaluated Models} & \textbf{Systems} \\
\midrule
Antigravity~\citep{google2025antigravity} & v1.5.15 & Gemini-4-Carbon, Gemini-4-Neon & 2 \\
Pi~\citep{zechner2025pi} & v0.73.1 & Qwen4-Max, MiniMax-M4, GLM-5.4, Kimi-K3.1-pro, DeepSeek-V4.1-flash, Grok-4.7 & 6 \\
Codex~\citep{openai2025codex} & v0.171.0 & GPT-6.1-sol, GPT-6.2-Astra, GPT-6.2-sol & 3 \\
Claude Code~\citep{anthropic2025claudecode} & v2.1.330 & Claude-Opus-5.5, Claude-Sonnet-5.5 & 2 \\
\midrule
\textbf{Protocol} & \multicolumn{3}{@{}l}{\textbf{Specification}} \\
\midrule
Sandbox & \multicolumn{3}{@{}l}{Offline Harbor container (4\,vCPU, 8\,GiB RAM, \texttt{no-network}); timeouts up to 14,400\,s} \\
Runs \& Scoring & \multicolumn{3}{@{}l}{160 tasks $\times$ 13 systems $=$ 2,080 runs (pass@1); unweighted macro-average over 3,352 criteria} \\
Judge \& Cost & \multicolumn{3}{@{}l}{DeepSeek-V4.1-flash~\citep{deepseek2026v41flash} (max effort); published list prices (native logs for Claude Code)} \\
\bottomrule
\end{tabularx}}
\end{table}

\subsection{Main Results}
\label{sec:comparisons}
Across all 2,080 runs in Table~\ref{tab:leader}, every system remains far below the $\ge 0.90$ practitioner bar, with means spanning 0.1272 to 0.2257 and averaging 0.1645. Gemini-4-Carbon on Antigravity ranks first at 0.2257, reaches at least 0.30 on 45 tasks, leads four domains and outscores Gemini-4-Neon by 2.98 points at paired $p=7.9\times 10^{-4}$ and Claude-Opus-5.5 by 3.65 points. Domain leaders split between analytical synthesis and campaign execution: Claude-Opus-5.5 leads Media Planning at 0.204 and ranks second in Measurement \& Review at 0.239, whereas both Claude models drop from 0.239 and 0.196 in Measurement \& Review to 0.132--0.175 across Influencer Marketing, Content Creation and Media Operations, while Gemini-4-Neon leads Influencer Marketing at 0.240, Codex GPT-6 systems place second to fourth in Media Operations at 0.188--0.197, and GLM-5.4 ranks fourth in Content Creation at 0.164.

\begin{table}[!t]
\centering
\caption{CMO-Bench leaderboard across all 160 anchored tasks, grouped by agent harness. Columns report the overall mean and six work-domain means; \textbf{bold} marks the highest score in each column and \underline{underline} marks the second highest.}\label{tab:leader}
{\small\setlength{\tabcolsep}{4.5pt}\renewcommand{\arraystretch}{1.09}
\begin{tabular*}{\linewidth}{@{\extracolsep{\fill}}lccccccc@{}}
\toprule
& & \multicolumn{2}{c}{Strategy \& Planning} & \multicolumn{3}{c}{Campaign Execution} & \multicolumn{1}{c}{Post-Review} \\
\cmidrule(lr){3-4}\cmidrule(lr){5-7}\cmidrule(l){8-8}
\textbf{Model} & \textbf{Overall} & \shortstack{Insight \&\\Strategies} & \shortstack{Media\\Planning} & \shortstack{Influencer\\Marketing} & \shortstack{Content\\Creation} & \shortstack{Media\\Operations} & \shortstack{Measurement\\\& Review} \\
\textit{Tasks ($N$)} & \textit{160} & \textit{38} & \textit{27} & \textit{23} & \textit{22} & \textit{18} & \textit{32} \\
\midrule
\rowcolor{cmoshade}\multicolumn{8}{@{}l}{\textbf{Antigravity}} \\
Gemini-4-Carbon~\citep{google2026gemini4carbon} & \textbf{0.2257} & \textbf{0.216} & \underline{0.193} & \underline{0.235} & \textbf{0.225} & \textbf{0.227} & \textbf{0.259} \\
Gemini-4-Neon~\citep{google2026gemini4neon} & \underline{0.1959} & 0.174 & 0.167 & \textbf{0.240} & \underline{0.175} & 0.180 & 0.238 \\
\midrule
\rowcolor{cmoshade}\multicolumn{8}{@{}l}{\textbf{Pi}} \\
Qwen4-Max~\citep{alibaba2026qwen4max} & 0.1792 & \underline{0.202} & 0.154 & 0.169 & 0.162 & 0.166 & 0.200 \\
MiniMax-M4~\citep{minimax2026m4} & 0.1527 & 0.155 & 0.132 & 0.174 & 0.158 & 0.141 & 0.155 \\
GLM-5.4~\citep{zai2026glm54} & 0.1484 & 0.131 & 0.130 & 0.166 & 0.164 & 0.148 & 0.162 \\
Kimi-K3.1-pro~\citep{moonshot2026kimi31pro} & 0.1479 & 0.132 & 0.143 & 0.167 & 0.135 & 0.159 & 0.161 \\
DeepSeek-V4.1-flash~\citep{deepseek2026v41flash} & 0.1384 & 0.117 & 0.126 & 0.155 & 0.153 & 0.138 & 0.152 \\
Grok-4.7~\citep{xai2026grok47} & 0.1272 & 0.120 & 0.114 & 0.151 & 0.122 & 0.114 & 0.141 \\
\midrule
\rowcolor{cmoshade}\multicolumn{8}{@{}l}{\textbf{Codex}} \\
GPT-6.1-sol~\citep{openai2026gpt61sol} & 0.1651 & 0.159 & 0.148 & 0.203 & 0.124 & 0.193 & 0.172 \\
GPT-6.2-Astra~\citep{openai2026gpt62} & 0.1605 & 0.134 & 0.152 & 0.203 & 0.142 & 0.188 & 0.166 \\
GPT-6.2-sol~\citep{openai2026gpt62} & 0.1530 & 0.132 & 0.119 & 0.185 & 0.150 & \underline{0.197} & 0.162 \\
\midrule
\rowcolor{cmoshade}\multicolumn{8}{@{}l}{\textbf{Claude Code}} \\
Claude-Opus-5.5~\citep{anthropic2026opus55} & 0.1892 & 0.174 & \textbf{0.204} & 0.159 & \underline{0.175} & 0.167 & \underline{0.239} \\
Claude-Sonnet-5.5~\citep{anthropic2026sonnet55} & 0.1551 & 0.145 & 0.141 & 0.162 & 0.142 & 0.132 & 0.196 \\
\bottomrule
\end{tabular*}}
\end{table}

\begin{figure}[!t]
\centering
\includegraphics[width=0.90\linewidth]{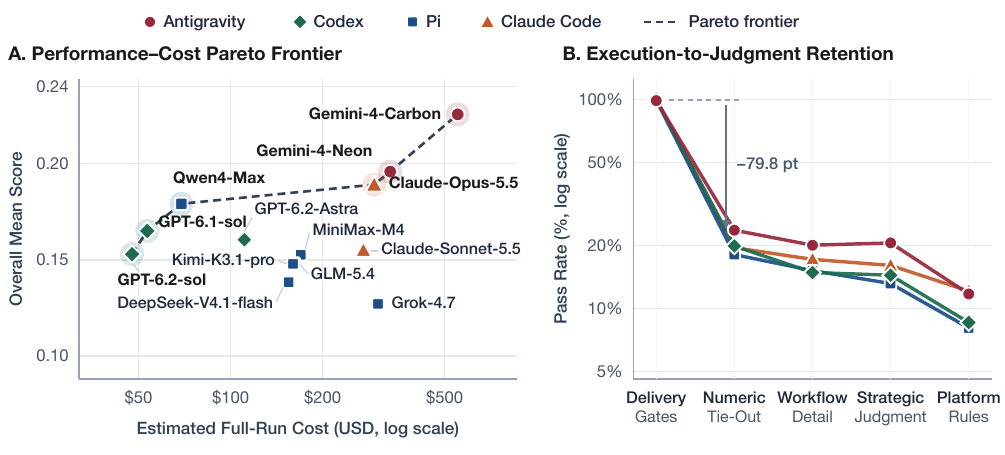}
\caption{Cost--performance frontier and execution--judgment cliff across CMO-Bench. (A)~Overall mean score against log-scale full-run API cost in USD across all 13 systems, with the dashed line marking the empirical Pareto frontier. (B)~Log-scale pass rates from delivery gates across 1,015 numeric, 722 workflow, 1,483 strategic and 132 platform-rule criteria, dropping 79.8 points right after file delivery.}\label{fig:pareto}\label{fig:capability}
\end{figure}

Higher API spend yields sharply diminishing returns along the cost--performance frontier in Figure~\ref{fig:pareto}(A). Full-suite costs span \$48 to \$552, yet gains flatten past a low-cost knee formed by GPT-6.2-sol at \$48, GPT-6.1-sol at \$53 and Qwen4-Max at \$69. Within Pi, Qwen4-Max reaches 0.1792 with seven zero-score tasks, outscoring MiniMax-M4 at 0.1527 and GLM-5.4 at 0.1484 at paired $p < 0.002$. Reaching the upper frontier across Claude-Opus-5.5 at \$294, Gemini-4-Neon at \$332 and Gemini-4-Carbon at \$552 requires up to eight times Qwen4-Max's spend for 4.65 extra points. Seven systems sit strictly inside this frontier: Claude-Sonnet-5.5 at \$272 and Grok-4.7 at \$303 cost four times as much as Qwen4-Max yet score 2.4 to 5.2 points lower, while GPT-6.2-Astra doubles GPT-6.1-sol's spend to \$111 at lower accuracy.

Decomposing pass rates across check groups in Figure~\ref{fig:pareto}(B) shows why extra spend falls short: capability collapses between file execution and commercial commitment. Systems deliver parseable files on 2,068 of 2,080 runs for a 99.4\% pass rate, at least 98.8\% per harness and zero read failures, yet pass rates plunge 79.8 points to 19.6\% on numeric tie-outs, 16.2\% on workflow detail, 15.1\% on strategic judgment and 9.4\% on platform rules. Across the 203 gated zero-score runs, median output tokens stay at 0.85 to 1.06 times each system's positive-run median on 10 of 13 systems, reaching 1.05 to 1.06 times on Claude-Opus-5.5, Claude-Sonnet-5.5 and Grok-4.7 on full-length files lacking commitments. Antigravity holds flat from workflow detail at 20.1\% to strategic judgment at 20.6\%, while Codex, Pi and Claude Code fall monotonically.

\subsection{Marketing Capability Analysis}
\label{sec:diagnostics}

\begin{figure}[!h]
\centering
\includegraphics[width=0.95\linewidth]{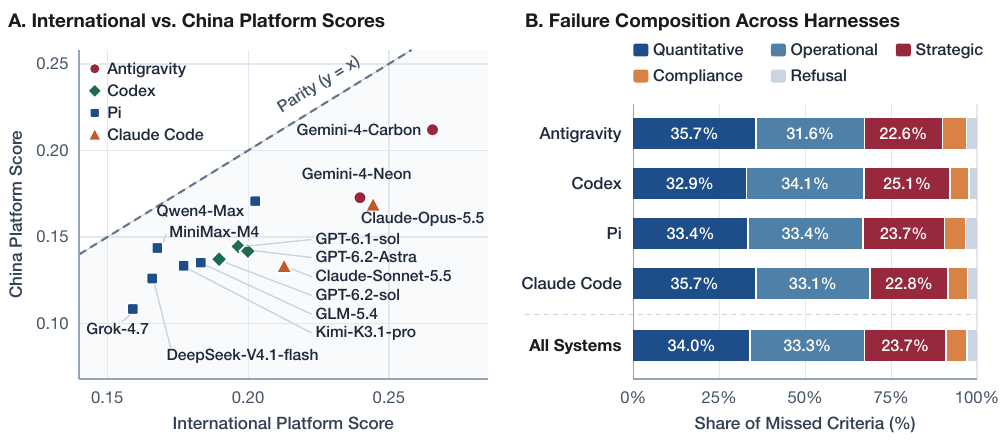}
\caption{Regional ecosystem gap and harness-invariant failure structure across CMO-Bench. (A)~Mean scores on the 80 China single-platform tasks against the 50 international single-platform tasks across all 13 systems; every system sits below the $y=x$ parity line, with steeper drops on US models. (B)~Proportional breakdown of 36,402 missed checks across all four harnesses and pooled runs.}\label{fig:ecosystem}
\end{figure}

\textbf{Regional platform ecosystem transfer.}\enspace
Accuracy drops sharply when briefs shift from single-channel Western playbooks to Chinese or multi-channel ecosystems in Figure~\ref{fig:ecosystem}(A). Pooled scores fall 5.2 points from 0.200 on the 50 international single-platform tasks to 0.148 on both the 80 China tasks covering rednote and Douyin and the 30 cross-platform tasks. US proprietary systems lose 6.1 points from international briefs at 0.213 to China tasks at 0.152 and cross-platform tasks at 0.153, with Claude-Opus-5.5 and Claude-Sonnet-5.5 falling from 0.244 and 0.213 internationally to 0.169 and 0.133 in China and 0.152 and 0.118 cross-platform. Conversely, the five China-origin models on Pi narrow the domestic drop to 3.7 points from 0.179 to 0.142 and average 0.141 cross-platform; Qwen4-Max reaches 0.171 in China, nearly matching Gemini-4-Neon at 0.173 despite a 3.7-point international gap. Because all five China-origin models run on Pi, these shifts combine regional platform familiarity with coupled harness execution.

\textbf{Harness-invariant commercial bottlenecks.}\enspace
Classifying all 36,402 missed checks from judge rationales in Figure~\ref{fig:ecosystem}(B) shows that scaffold choice shifts headline scores without altering the core failure mode. Despite a 1.77-fold accuracy spread across systems, commercial judgment deficits explain 89.9\% to 92.2\% of misses on every harness and 90.9\% overall: quantitative tie-out errors account for 34.0\%, operational workflow omissions 33.3\% and strategic positioning gaps 23.7\% in Table~\ref{tab:app-failures}. Failed deliverables repeatedly copy isolated numbers without reconciling cross-file budget scenarios, omit approval chains and paid-boost thresholds, or miss audience constraints in upstream briefs. Backbones shift only the internal error balance: Gemini-4-Carbon and MiniMax-M4 record the fewest strategic misses at 548 and 626, whereas GLM-5.4 posts the lowest quantitative miss count at 903 while trailing on operational workflow depth and brand positioning.

\textbf{Two-sided compliance miscalibration.}\enspace
The remaining 9.1\% of missed checks expose miscalibrated regulatory and commercial risk across deliverables. Delivery and compliance defects total 6.1\% of misses, or 2,204 checks: only 255 arise from the 12 empty-directory runs, whereas 1,949 occur inside readable files using prohibited copy, omitting statutory disclosures or dropping tracking identifiers. Conversely, over-conservative refusals represent 3.0\% of misses, or 1,091 instances from 2.0\% on GPT-6.2-Astra and GPT-6.2-sol to 3.8\% on MiniMax-M4 and Grok-4.7, where agents replace mandated audience targeting, reach concentration or trial commitments with generic disclaimers. Frontier agents thus fail on both governance sides: they overlook platform rules while substituting abstentions for required commitments.

\textbf{Workspace complexity across campaign stages.}\enspace
Accuracy declines further as workspace clutter expands and decisions shift from retrospective attribution to forward commitment. On the 42 tasks with 15 or more files, pooled scores fall from 0.170 on smaller workspaces to 0.150, with 11 of 13 systems dropping below their smaller-workspace mean and Gemini-4-Carbon, Claude-Opus-5.5, Claude-Sonnet-5.5 and Grok-4.7 losing 3.2 to 4.8 points as constraints scatter across spreadsheets, decks and emails. Across primary cutoff stages in Table~\ref{tab:app-cohorts}, pooled accuracy reaches 0.185 post-campaign where delivery logs anchor verification, versus 0.158 pre-campaign and 0.160 in-campaign under decision-time unobservability; Claude-Opus-5.5 and Claude-Sonnet-5.5 fall from 0.229 and 0.195 post-campaign to 0.157 and 0.119 in-campaign.

\section{Conclusion}
\label{sec:conclusion}

CMO-Bench evaluates marketing judgment across the full campaign lifecycle, covering six work domains and three campaign stages from planning through execution to review across 160 reverse-reconstructed practitioner tasks, 2,106 realistic workspace files and 3,352 evidence-anchored binary criteria. Evaluating 13 frontier model--harness systems across 2,080 offline runs exposes a stark execution--judgment chasm: agents clear file-delivery gates on 99.4\% of runs yet reach mean scores of only 0.1272 to 0.2257 against a $\ge 0.90$ practitioner Oracle bar, with 90.9\% of missed checks driven by quantitative tie-out, operational workflow and strategic positioning deficits. Accuracy further drops 5.2 points on China and cross-platform ecosystems, degrades on 15+ file workspaces, splits compliance errors between in-file rule violations and over-conservative refusals, and leaves over 70 percentage points of headroom above the top system. Closing this gap requires moving beyond surface file generation toward modular domain skills~\citep{noumena2025skill}, persistent cross-file state tracking, localized platform-rule grounding and explicit commercial commitment under decision-time uncertainty.

\subsection*{Limitations}
Artifact-level grading evaluates the commercial quality of completed marketing deliverables under decision-time information, whereas realized revenue, return on advertising spend and organizational productivity also depend on live execution, market dynamics and adoption~\citep{brynjolfsson2025genai}. Our release reflects the platforms, markets and file-based workflows represented in the 160-task corpus, evaluates systems under pass@1 only, and scores binary criteria with a single fixed judge model (DeepSeek-V4.1-flash at maximum effort, scored identity-blind). Because models are evaluated inside four distinct agent harnesses, cross-harness comparisons measure coupled systems rather than isolated backbones~\citep{yang2024sweagent}; isolating how modular marketing skills~\citep{noumena2025skill}, structured campaign state and proactive preference elicitation across multi-turn sessions~\citep{wu2026ask} shift accuracy under a fixed backbone remains an open diagnostic step. Finally, while alternative-credit clauses accommodate constraint-respecting strategies, separating hard-constraint satisfaction from strategic-intent alignment, annotating deontic rule obligations and releasing structured decision graphs over source anchors remain valuable directions for future releases.

\subsection*{Acknowledgments}
We thank the senior marketing practitioners who authored tasks, reference deliverables, and decision rationales grounded in real-world marketing scenarios, and the team members who compiled workspaces, maintained Harbor infrastructure, and audited all 3,352 criteria. All benchmark tasks and materials have been independently adapted and sanitized for research evaluation and contain no confidential client information, proprietary business secrets, or NDA-protected data.

\begingroup\small
\setlength{\bibsep}{0.3pt}
\apptocmd{\thebibliography}{\hyphenpenalty=6000\relax\rightskip=0pt plus .26\linewidth\relax\parfillskip=0pt plus .025\linewidth\relax}{}{}
\bibliographystyle{plainnat}
\bibliography{references}
\endgroup
\clearpage
\appendix
\renewcommand{\thesection}{\Alph{section}}

\begin{cmobox}{Appendix Table of Contents}
\footnotesize
\renewcommand{\arraystretch}{1.18}
\begin{tabularx}{\linewidth}{@{}l X@{}}
\textbf{Appendix~\ref{app:construction}} & \textbf{Benchmark Construction Details} \dotfill\ \pageref{app:construction} \\
\quad \ref{app:taxonomy} & Taxonomy Details (Tables~\ref{tab:app-scenarios}--\ref{tab:app-formats}) \dotfill\ \pageref{app:taxonomy} \\
\quad \ref{app:pipeline} & Construction Pipeline Details \dotfill\ \pageref{app:pipeline} \\
\quad \ref{app:cards} & Representative Task Cards \dotfill\ \pageref{app:cards} \\[2pt]
\textbf{Appendix~\ref{app:evaluation}} & \textbf{Evaluation Pipeline Details} \dotfill\ \pageref{app:evaluation} \\
\quad \ref{app:sandbox} & Sandbox Architecture \dotfill\ \pageref{app:sandbox} \\
\quad \ref{app:verification} & Verification Protocol \dotfill\ \pageref{app:verification} \\
\quad \ref{app:harnesses} & Agent Harness Internals (Table~\ref{tab:app-harnesses}) \dotfill\ \pageref{app:harnesses} \\[2pt]
\textbf{Appendix~\ref{app:results}} & \textbf{Extended Experimental Results} \dotfill\ \pageref{app:results} \\
\quad \ref{app:psychometrics} & Psychometric Construct Validity (Figure~\ref{fig:app-psychometrics}) \dotfill\ \pageref{app:psychometrics} \\
\quad \ref{app:efficiency} & Resource Efficiency Analysis (Table~\ref{tab:app-efficiency}) \dotfill\ \pageref{app:efficiency} \\
\quad \ref{app:cohorts} & Cohort Breakdown (Table~\ref{tab:app-cohorts}) \dotfill\ \pageref{app:cohorts} \\
\quad \ref{app:failures} & Failure Taxonomy Protocol (Table~\ref{tab:app-failures}) \dotfill\ \pageref{app:failures} \\
\quad \ref{app:heatmap} & Per-Task Score Heatmap (Figure~\ref{fig:app-heatmap}) \dotfill\ \pageref{app:heatmap} \\
\end{tabularx}
\end{cmobox}

\section{Benchmark Construction Details}
\label{app:construction}

\subsection{Taxonomy Details}
\label{app:taxonomy}
CMO-Bench groups digital marketing work into three stages of the campaign lifecycle, six work domains and eighteen workflow scenarios. Informed by the IAB Digital Media Buying and Planning Certification blueprint~\citep{iab_dbpc}, the taxonomy adapts media planning, execution optimization and measurement into modern brand and agency practice by adding creator partnerships, seeding and creative execution. Each anchored task receives one primary campaign stage and one primary work domain reflecting its governing business decision: 94 pre-campaign tasks cover insight, planning, creator selection and creative scripting; 31 in-campaign tasks cover active media operations, creator scheduling and compliance review; and 35 post-campaign tasks cover attribution, profit reconciliation and pilot evaluation.

\begin{table}[!ht]
\centering
\caption{Six work domains and eighteen workflow scenarios across the campaign lifecycle. Domain counts reflect primary-objective assignment across all 160 tasks spanning pre-campaign, in-campaign and post-campaign stages.}\label{tab:app-scenarios}
{\footnotesize\setlength{\tabcolsep}{4pt}\renewcommand{\arraystretch}{1.14}
\begin{tabularx}{\linewidth}{@{}>{\raggedright\arraybackslash}p{3.0cm} c >{\raggedright\arraybackslash}p{3.8cm} >{\raggedright\arraybackslash}X@{}}
\toprule
\textbf{Work Domain} & \textbf{Stage} & \textbf{Workflow Scenario} & \textbf{Typical Business Trigger \& Deliverable} \\
\midrule
\multirow{3}{3.0cm}{\raggedright Insight \& Strategies\\(38 tasks)}
 & Pre & Category \& SKU opportunity & Market sizing, search demand audit, price-band entry memo \\
 & Pre & Brand positioning \& messaging & Audience segmentation, review mining, differentiated claim map \\
 & Pre & Competitor teardown \& pitch & Competitive content and search audit, annual strategy deck \\
\midrule
\multirow{3}{3.0cm}{\raggedright Media Planning\\(27 tasks)}
 & Pre & Promotional festival plan & Phased festival pacing, channel placement mix, KPI workbook \\
 & Pre & Seeding \& search capture & Keyword strategy, plan to turn exposure into searches \\
 & Pre & Budget-capped channel mix & Ceiling-bound reallocation, efficiency trade-offs, acceptance KPIs \\
\midrule
\multirow{3}{3.0cm}{\raggedright Influencer Marketing\\(23 tasks)}
 & Pre & Candidate pool screening & Creator roster denoising, fit and pricing audit, shortlist table \\
 & In & Tiered matrix \& calendar & Head, mid and KOC tiering, live-stream and content schedule \\
 & Post & Roster governance specs & Cross-brand selection SOP, creator brief standard, asset roster \\
\midrule
\multirow{3}{3.0cm}{\raggedright Content Creation\\(22 tasks)}
 & Pre & Strategy to creator brief & Platform-native hooks, short-video storyboards, shooting briefs \\
 & In & E-commerce listing pack & Localized product copy and multi-image visual specs from reviews \\
 & In & Regulated compliance audit & Health, cosmetics and insurance claim review, rewrite ledger \\
\midrule
\multirow{3}{3.0cm}{\raggedright Media Operations\\(18 tasks)}
 & In & Live anomaly diagnosis & Actions for spend drops, CPA spikes and conversion losses \\
 & In & Cold-start \& A/B scaling & Signal-versus-noise test audit, scale-iterate-kill schedule \\
 & Post & Weekly vertical monitoring & Trend and sentiment digest, weekly team scheduling plan \\
\midrule
\multirow{3}{3.0cm}{\raggedright Measurement \& Review\\(32 tasks)}
 & Post & Campaign wrap-up review & Cross-source attribution summary, next-cycle reallocation plan \\
 & Post & Off-site attribution \& P\&L & Impression-to-GMV reconciliation, margin model \\
 & Post & Pilot evaluation \& rollout & Regional or community pilot ROI bounds, expansion roadmap \\
\bottomrule
\end{tabularx}}
\end{table}

Across the platform ecosystem summarized in Table~\ref{tab:key-stats}, the 50 international single-platform tasks span 12 channels led by YouTube with 15 tasks and Meta with 12 tasks. The remaining 23 tasks grouped under Other International cover X with seven tasks, Shopee with five tasks, two tasks each on TikTok, LinkedIn and broadcast video on demand or connected television, and one task each on Reddit, Pinterest, Twitch, MercadoLibre and Spotify. Together with 49 rednote tasks, 31 Douyin tasks and 30 cross-platform workflows, the benchmark spans 15 distinct platform cohorts whose operational mechanics range from social search capture and live commerce to programmatic lift testing.

Workspace inputs and practitioner reference deliverables span heterogeneous business file types rather than uniform text prompts. Across all 160 tasks, agent workspaces contain 2,106 sanitized files across 14 formats with a median of seven files per task, a mean of 13.2 and a range from two to 87 files; 42 tasks include 15 or more input files. Practitioner reference deliverables comprise 223 static deliverable files across 10 formats, with 27 tasks pairing a primary strategy report or slide deck with companion workbooks or visual assets. All 160 task briefs are written in concise Chinese with native-language workspace files preserved across Chinese, English and Portuguese markets.

\begin{table}[!ht]
\centering
\caption{Workspace input and practitioner reference deliverable file formats across all 160 CMO-Bench tasks. Workspaces total 2,106 sanitized files across 14 formats with a median of seven per task; Other Input groups HTML, JSON, NDJSON, YAML and WebP.}\label{tab:app-formats}
{\footnotesize\setlength{\tabcolsep}{4.5pt}\renewcommand{\arraystretch}{1.14}
\begin{tabularx}{\linewidth}{@{}>{\raggedright\arraybackslash}X rr c >{\raggedright\arraybackslash}X rr@{}}
\toprule
\textbf{Workspace Input Format} & \textbf{Files} & \textbf{Share} & & \textbf{Expert Deliverable Format} & \textbf{Files} & \textbf{Share} \\
\cmidrule(r){1-3}\cmidrule(l){5-7}
Spreadsheet (\texttt{.xlsx}) & 538 & 25.5\% & & Portable Document (\texttt{.pdf}) & 92 & 41.3\% \\
Markdown (\texttt{.md}) & 450 & 21.4\% & & Interactive Report (\texttt{.html}) & 51 & 22.9\% \\
Delimited Table (\texttt{.csv}) & 280 & 13.3\% & & Visual Asset (\texttt{.png}) & 28 & 12.6\% \\
Email Thread (\texttt{.eml}) & 244 & 11.6\% & & Structured Brief (\texttt{.md}) & 28 & 12.6\% \\
Document Export (\texttt{.pdf}) & 242 & 11.5\% & & Presentation Deck (\texttt{.pptx}) & 11 & 4.9\% \\
Word Document (\texttt{.docx}) & 216 & 10.3\% & & Data Table (\texttt{.csv}) & 4 & 1.8\% \\
Image Asset (\texttt{.png}) & 67 & 3.2\% & & Plain Text (\texttt{.txt}) & 4 & 1.8\% \\
Plain Text (\texttt{.txt}) & 29 & 1.4\% & & Workbook (\texttt{.xlsx}) & 3 & 1.3\% \\
Slide Deck (\texttt{.pptx}) & 16 & 0.8\% & & Word Document (\texttt{.docx}) & 1 & 0.4\% \\
Other Input (5 formats) & 24 & 1.1\% & & Structured JSON (\texttt{.json}) & 1 & 0.4\% \\
\cmidrule(r){1-3}\cmidrule(l){5-7}
\rowcolor{cmoboxbg}
\textbf{Total (14 formats)} & \textbf{2{,}106} & \textbf{100.0\%} & \cellcolor{white} & \textbf{Total (10 formats)} & \textbf{223} & \textbf{100.0\%} \\
\bottomrule
\end{tabularx}}
\end{table}

\subsection{Construction Pipeline Details}
\label{app:pipeline}
Expanding the five-stage collaborative workflow introduced in Section~\ref{sec:construction} and Figure~\ref{fig:construction}, CMO-Bench converts completed practitioner campaigns into isolated evaluation containers through five structured gates adapted from Agents' Last Exam~\citep{sun2026agentslastexam}.

\textbf{Stage 1: Practitioner intake.} Senior agency and in-house marketing leads author realistic campaign scenarios, sanitized workspace files, and reference deliverables alongside structured deontic scoring guidance in a centralized intake database, with every source file undergoing anonymization and confidentiality screening before authoring begins. Guidance explicitly separates mandatory commercial requirements, value-adding alternatives and disqualifying errors or fabrications, with 190 of 193 curated source records providing full deontic annotations.

\textbf{Stage 2: Brief and contract compilation.} Task authors collaborate with authoring agents to reconstruct a concise decision-time brief specifying the stakeholder objective, cutoff date, hard constraints and expected deliverable formats while stripping post-hoc outcomes and explicit conflict hints. Deontic expert guidance is compiled into 20 to 24 equal-weight binary criteria organized across four to five domain dimensions, with every criterion anchored to documentary workspace evidence, pass and failure boundaries and an alternative-credit clause; regulated tasks in health supplements, cosmetics and insurance penalize unsubstantiated claims, prohibited copy and missing statutory disclosures.

\textbf{Stage 3: Offline packaging and boundary replay.} Each task is assembled inside a reproducible Harbor container~\citep{merrill2026terminalbench} separating the agent-visible decision state from the hidden evaluation stack. Before human review, every task must clear static schema validation alongside live end-to-end verification showing that the practitioner reference deliverable (the Oracle ceiling) scores at least 0.90 while an empty submission scores exactly 0.000 without verifier shortcuts.

\textbf{Stage 4: Human review workbench.} Domain reviewers inspect each task inside an internal side-by-side review workbench displaying the brief, workspace inventory, binary contracts, reference deliverable and blind trial outputs from authoring-stage baselines. Reviewers verify factual provenance, check whether brief constraints are unambiguous and route defects back to Stage~2 for revision; tasks solvable via trivial workspace copying or unable to separate substantive commercial judgment from surface fluency are excluded rather than patched, and rubrics are never tuned on leaderboard rankings.

\textbf{Stage 5: Psychometric construct validation.} Admitted tasks undergo corpus-level construct validation grounded in Bean et al.~\citep{bean2025measuring} and BetterBench~\citep{reuel2024betterbench}, verifying strong item--rest discrimination across the 11 independent frontier systems alongside high internal reliability and negligible correlation between task scores and response length.

\clearpage
\subsection{Representative Task Cards}
\label{app:cards}
To make task specifications, workspace clutter and commercial grading concrete at the individual instance level, we present four representative task cards spanning all three campaign stages, four work domains, four social platforms and both domestic Chinese and international markets. Each card details the decision-time brief, upstream files, implicit trade-offs, binary contract structure and observed scores across our 13 frontier systems.

\begin{cmotaskcard}{Task Card 1: Health-Supplement Portfolio Positioning on rednote}{Pre-Campaign $\cdot$ Insight \& Strategies $\cdot$ China $\cdot$ rednote $\cdot$ 6 Workspace Files $\cdot$ 22 Criteria $\cdot$ $r_{t,-t}=0.683$}
\textbf{Objective:} Act as rednote growth strategy lead for a nutrition brand ahead of an April 2025 review meeting. Deliver a portfolio investment strategy across five supplement categories and a full-year launch blueprint for the featured fish oil supplement while addressing stakeholder hypotheses in the review email.\\[1.5pt]
\textbf{Workspace Inputs:} Six workspace files across spreadsheets, PDFs and email: launch review email, cross-platform audience penetration table, five-category dual-platform competitive export, fish-oil search queries across six scenarios, competitor sponsored-note workbook and product selling-point cards.\\[1.5pt]
\textbf{Implicit Commercial Challenges:} Reconciling Tmall GMV and rednote search share into a four-quadrant investment map across calcium, protein, fish oil, multivitamins and glucosamine; detecting declining head terms alongside rising persona queries; prioritizing gifting, memory and anti-inflammation tiers; and obeying Chinese health-supplement advertising regulations without equating social buzz to e-commerce revenue.\\[1.5pt]
\textbf{Deliverables \& Observed Frontier Performance:} Strategy PDF graded across four dimensions totaling 22 binary criteria. Thirteen frontier systems average 0.108, led by Gemini-4-Carbon at 0.182 with six systems tied next at 0.136, down to 0.045 at the bottom. Frontier runs routinely report rednote share alone while dropping Tmall cross-platform quadrants, persona search nuances and statutory claim-compliance rules.
\end{cmotaskcard}

\begin{cmotaskcard}{Task Card 2: 3D-Printed Running Shoe Launch on Reddit}{Pre-Campaign $\cdot$ Media Planning $\cdot$ International $\cdot$ Reddit $\cdot$ 11 Workspace Files $\cdot$ 20 Criteria $\cdot$ $r_{t,-t}=0.799$}
\textbf{Objective:} Act as North America social media lead for a sportswear brand launching a running shoe with a 3D-printed midsole. Design a full-cycle Reddit community campaign combining an expert Ask Me Anything session with evergreen paid formats across running and 3D-printing communities.\\[1.5pt]
\textbf{Workspace Inputs:} Eleven workspace files across spreadsheets, documents, PDFs, CSVs, plain text and email: launch brief, platform rate cards, brand lift benchmarks, community moderator guidelines, technical Q\&A logs, retail benchmarks and stakeholder planning emails.\\[1.5pt]
\textbf{Implicit Commercial Challenges:} Aligning unaided awareness KPIs, interest and community targeting and a four-format ad sequence across teaser carousels, a one-hour live session, live reminder cards and post-event highlight videos; crafting native hooks tailored separately to runners of all abilities and 3D-printing enthusiasts; and holding strict Headroom Lift discipline without conflating awareness lift with direct sales.\\[1.5pt]
\textbf{Deliverables \& Observed Frontier Performance:} Media planning PDF graded across four dimensions totaling 20 binary criteria. Frontier systems average 0.331, led by Gemini-4-Carbon and Qwen4-Max at 0.450, down to 0.200 at the bottom. Common misses replace unaided awareness with generic awareness, omit multi-expert carousel sequencing and narrow positioning away from broad-ability runners and community hooks.
\end{cmotaskcard}

\begin{cmotaskcard}{Task Card 3: Essential Oil 90-Day Cold Start on Douyin}{In-Campaign $\cdot$ Media Operations $\cdot$ China $\cdot$ Douyin $\cdot$ 5 Workspace Files $\cdot$ 22 Criteria $\cdot$ $r_{t,-t}=0.561$}
\textbf{Objective:} Act as Douyin growth and live-commerce lead for an essential-oil skincare brand at kickoff. Build an executive 90-day cold-start plan uniting official account positioning, short-video seeding, self-operated live rooms, creator partnerships and private-domain distribution.\\[1.5pt]
\textbf{Workspace Inputs:} Five workspace files across Word documents, spreadsheets and PDFs: cold-start project brief, registered SKU and efficacy filing workbook, cross-platform trend and six-competitor account tracker, early internal operating draft and Douyin cosmetics live-stream compliance guide.\\[1.5pt]
\textbf{Implicit Commercial Challenges:} Separating rednote category buzz from Douyin age and female audience structure; benchmarking dual-account live-room economics and low-price traffic hooks against premium full-size conversion across six competitors; anchoring hero SKUs in the mid-to-high luxury price band; designing phased live-duration scaling paired with paid amplification; and enforcing cosmetics claim compliance.\\[1.5pt]
\textbf{Deliverables \& Observed Frontier Performance:} Presentation deck graded across five dimensions totaling 22 binary criteria. Frontier systems average 0.108, peaking at 0.227 on Gemini-4-Carbon and 0.182 on Gemini-4-Neon, with one system scoring 0.000 despite delivering a readable slide deck. Agents routinely misplace the brand into mass-market price bands and omit competitor unit-economics mechanics and live-room pacing rules.
\end{cmotaskcard}

\begin{cmotaskcard}{Task Card 4: Public Health Broadcast Social Review on X}{Post-Campaign $\cdot$ Measurement \& Review $\cdot$ International $\cdot$ X $\cdot$ 7 Workspace Files $\cdot$ 20 Criteria $\cdot$ $r_{t,-t}=0.688$}
\textbf{Objective:} Act as social measurement lead for a men's health campaign following a live 90-minute television broadcast. Deliver a post-campaign evaluation auditing live social reach, creator audience gender skew, organic topic spillover and a 2026 plan capped at \pounds 85,000.\\[1.5pt]
\textbf{Workspace Inputs:} Seven workspace files across Word documents, spreadsheets, PDFs and email: post-broadcast review brief, autumn social-listening exports, creator demographic breakdown tables, live broadcast timeline metrics, charity disclosure guidelines and stakeholder planning emails.\\[1.5pt]
\textbf{Implicit Commercial Challenges:} Preserving strict metric hygiene between 590 million potential impressions and unique reach; reconciling impression counts with 100,000+ posts and 14,000+ challenge submissions; diagnosing female audience skew in early pop-star waves while balancing female sharing support against a 50:50 target; and separating tagged buzz from organic eightfold discussion lift without claiming clinical screening rates.\\[1.5pt]
\textbf{Deliverables \& Observed Frontier Performance:} Post-campaign review PDF graded across four dimensions totaling 20 binary criteria. Frontier systems average 0.315, led by Gemini-4-Neon at 0.550 and Gemini-4-Carbon at 0.500 versus 0.150 on DeepSeek-V4.1-flash at the bottom. Weaker runs treat impressions as unique individuals or misattribute cumulative multi-month organic spillover solely to the television broadcast night.
\end{cmotaskcard}

\clearpage
\section{Evaluation Pipeline Details}
\label{app:evaluation}

\subsection{Sandbox Architecture}
\label{app:sandbox}
Every evaluation run executes inside a dedicated Harbor container~\citep{merrill2026terminalbench} provisioned with 4\,vCPU and 8\,GiB RAM under strict \texttt{no-network} isolation. During rollout, the agent accesses only the decision-time brief and the mounted read-only workspace folder while writing deliverables to an isolated output directory. Reference deliverables, binary contracts and scoring scripts remain outside the container and mount strictly after rollout closes, preventing leakage or web lookup.

Once rollout completes, a separate verifier process discovers every non-empty deliverable across 17 supported file types spanning text formats, structured tables, office documents, web reports, slide decks and raster images. Spreadsheets are inspected for cached formula values and recalculated via headless LibreOffice whenever uncached formulas appear, ensuring derived totals match human inspection. Documents and PDFs preserve layout reading order during extraction; whenever a PDF, slide deck or standalone image contains minimal native text, rendered pages are transcribed up to 48 pages so visual decks, charts and posters enter grading alongside text reports.

\subsection{Verification Protocol}
\label{app:verification}
Verification follows the gated score formulation in Eq.~\eqref{eq:task-score}, separating minimal delivery integrity from substantive commercial evaluation. Two deterministic delivery gates verify only that at least one supported non-empty file exists in the output directory and that the unified parser extracts at least 20 non-whitespace characters or readable visual content. Keywords, numbers and templates stay outside zero-out gates so layout style never confounds commercial judgment~\citep{bean2025measuring}.

Deliverables clearing both gates advance to rubric grading across 20 to 24 equal-weight binary criteria per task, totaling 3,352 contracts grouped into four substantive check families: 1,015 numeric tie-out checks verifying budgets, unit economics, lift denominators and cross-file reconciliation; 722 workflow-detail checks verifying schedules, approval chains, stop-loss thresholds and execution SOPs; 1,483 strategic judgment checks verifying audience segmentation, positioning trade-offs and channel fit; and 132 platform-rule checks verifying statutory disclosures, prohibited copy bans and platform naming constraints. Each criterion is graded by a single fixed judge model, DeepSeek-V4.1-flash~\citep{deepseek2026v41flash}, at temperature 0.0 and maximum reasoning effort, batched by top-level rubric dimension for consistent context~\citep{hashemi2024llmrubric,chen2024mllmjudge}.

\begin{cmobox}{Neutral Judge Prompt Contract}
\small
\begin{enumerate}[leftmargin=1.4em, itemsep=2pt, topsep=1pt]
\item \textbf{Identity blindness:} The judge receives only the parsed candidate deliverable and dimension-grouped binary contracts. Model identity, harness, provider origin and task rank remain withheld, and reference files are never short-circuited for matching.
\item \textbf{Structured exhaustive output:} Each dimension batch returns strict JSON covering every criterion identifier with a binary verdict, verbatim supporting quotes and a concise factual rationale, retrying automatically on malformed or truncated responses.
\item \textbf{Programmatic quote verification:} Every passing verdict must cite verbatim excerpts found in the normalized deliverable. Unsupported passes without grounded excerpts are rejected programmatically to block generic prose.
\item \textbf{Constraint-respecting equivalence:} Passing verdicts check whether the deliverable meets the commercial pass boundary or a valid alternative strategy without triggering the failure boundary, crediting sound reasoning beyond exact wording.
\end{enumerate}
\end{cmobox}

\subsection{Agent Harness Internals}
\label{app:harnesses}
Because agent scaffolding governs file inspection, shell scripting, error recovery and context compaction~\citep{yang2024sweagent}, CMO-Bench evaluates four production agent harnesses across 13 model configurations under identical locked task containers. All four harnesses expose bash execution, multi-file read and write tools and workspace search inside the offline sandbox, run with high reasoning effort enabled where supported, and enforce a per-task wall-clock cap up to 14,400 seconds. Transport or container faults trigger clean retries, whereas completed runs leaving an empty output directory score zero.

To support multimodal inspection of charts, ad creatives and slide screenshots on Pi without triggering request-payload overflows, all six Pi configurations load a symmetric three-tier image guard capping individual images at 1,568 pixels along the long edge and 900\,KB JPEG size, downgrading older preview turns into text references and enforcing a four-image per-request payload ceiling. Table~\ref{tab:app-harnesses} documents the tool surface and published provider token rates used to compute the full-suite API costs reported in Section~\ref{sec:comparisons} and Appendix~\ref{app:efficiency}.

\newpage
\begin{table}[!ht]
\centering
\caption{Evaluated agent harnesses, tool surfaces and published provider token rates in USD per 1M tokens behind full-suite API costs across all 13 systems. Claude Code uses native billing; other runs price recorded input, cached and output tokens.}\label{tab:app-harnesses}
{\footnotesize\setlength{\tabcolsep}{4.5pt}\renewcommand{\arraystretch}{1.12}
\begin{tabularx}{\linewidth}{@{}l l >{\raggedright\arraybackslash}X rrr@{}}
\toprule
\textbf{System} & \textbf{Harness} & \textbf{Tool Surface \& Visual Input Mode} & \textbf{Input} & \textbf{Cached} & \textbf{Output} \\
\midrule
Gemini-4-Carbon & Antigravity & Shell, file edit, workspace inspection & \$4.00 & \$0.200 & \$20.00 \\
Gemini-4-Neon & Antigravity & Shell, file edit, workspace inspection & \$3.00 & \$0.150 & \$15.00 \\
\midrule
Qwen4-Max & Pi & Shell, file edit, guarded image viewer & \$1.50 & \$0.075 & \$4.50 \\
MiniMax-M4 & Pi & Shell, file edit, guarded image viewer & \$0.80 & \$0.050 & \$3.10 \\
GLM-5.4 & Pi & Shell, file edit, guarded image viewer & \$1.18 & \$0.290 & \$4.00 \\
Kimi-K3.1-pro & Pi & Shell, file edit, guarded image viewer & \$2.00 & \$0.200 & \$10.00 \\
DeepSeek-V4.1-flash & Pi & Shell, file edit, guarded image viewer & \$0.30 & \$0.006 & \$1.20 \\
Grok-4.7 & Pi & Shell, file edit, guarded image viewer & \$2.00 & \$0.500 & \$6.00 \\
\midrule
GPT-6.1-sol & Codex & Shell, patch edit, workspace search & \$2.00 & \$0.100 & \$10.00 \\
GPT-6.2-Astra & Codex & Shell, patch edit, workspace search & \$8.00 & \$0.400 & \$40.00 \\
GPT-6.2-sol & Codex & Shell, patch edit, workspace search & \$2.00 & \$0.100 & \$10.00 \\
\midrule
Claude-Opus-5.5 & Claude Code & Shell, file edit, search, native billing & \$4.00 & \$0.200 & \$20.00 \\
Claude-Sonnet-5.5 & Claude Code & Shell, file edit, search, native billing & \$3.00 & \$0.200 & \$10.00 \\
\bottomrule
\end{tabularx}}
\end{table}

\section{Extended Experimental Results}
\label{app:results}

\subsection{Psychometric Construct Validity}
\label{app:psychometrics}
\begin{figure}[!ht]
\centering
\includegraphics[width=\linewidth]{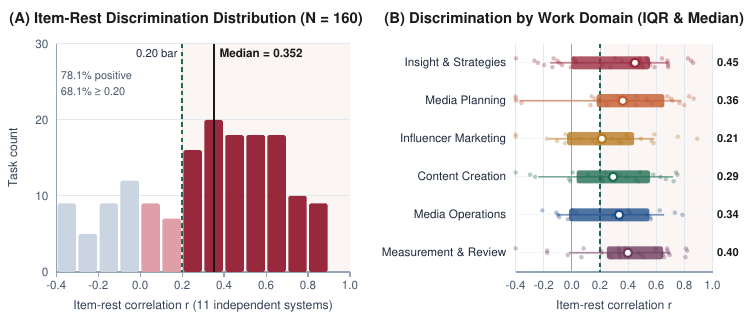}
\caption{Psychometric construct validity across all 160 anchored tasks in CMO-Bench evaluated over the 11 independent frontier systems. (A)~Distribution of item--rest discrimination $r_{t,-t}$ relative to the 0.20 strong-discrimination bar and corpus median of 0.352. (B)~Domain-level interquartile ranges, individual task points and medians across all six work domains.}\label{fig:app-psychometrics}
\end{figure}

Following the construct-validity framework of Bean et al.~\citep{bean2025measuring}, we audit benchmark quality across internal consistency, item discrimination, statistical power and confounder independence using the 2,080 scored runs. To prevent circularity from authoring-stage calibration, item--rest discrimination $r_{t,-t}$ in Eq.~\eqref{eq:discrimination} is evaluated over the 11 independent frontier systems never used during task authoring or automated rubric judging, excluding Kimi-K3.1-pro and DeepSeek-V4.1-flash. Across all 160 tasks, median $r_{t,-t}$ reaches 0.352 with a mean of 0.312; 125 of 160 tasks, or 78.1\%, are positive and 109, or 68.1\%, exceed the 0.20 psychometric threshold for strong discrimination. Every work domain achieves a strong median discrimination between 0.214 in Influencer Marketing and 0.449 in Insight \& Strategies, as Figure~\ref{fig:app-psychometrics} illustrates.

Corpus-level reliability and statistical power further confirm that CMO-Bench cleanly separates frontier capability rather than amplifying grading noise~\citep{tan2025judgebench}. Across all 13 systems and 160 tasks, Cronbach's $\alpha$ reaches 0.945, and 500 random 80-versus-80 task splits yield a mean Spearman--Brown reliability of 0.953 alongside a median rank correlation of 0.860. Across the 78 pairwise system comparisons, 51 pairs, or 65.4\%, separate cleanly under paired two-sided $t$-tests at $p < 0.05$, with a median paired task-score standard deviation of 0.111 and an 80\%-power minimum detectable effect of 2.48 percentage points. Pairwise cross-domain correlations across all 15 domain pairs average $r = 0.656$ with a range from 0.463 to 0.903, suggesting that performance across domains shares a common component while varying by specialty. Finally, confounder tests rule out verbosity and artifact-padding gaming: within-system correlation stays near zero for both total token volume at median $r = 0.038$ and submitted file count at median $r = 0.031$, while practitioner reference deliverables average 0.9913 across 160 tasks with 138 scoring 1.000 and all scoring at least 0.900, and empty submissions score 0.000 throughout.

\subsection{Resource Efficiency Analysis}
\label{app:efficiency}
Table~\ref{tab:app-efficiency} details total uncached input tokens, cached read tokens, output tokens, full-run API spend, delivery-gate pass rates, gated zero-score counts and workspace-size sensitivity across all 13 systems. Token volume decouples sharply from commercial accuracy: DeepSeek-V4.1-flash consumes 2.19 billion total tokens and 31.31 million output tokens yet scores 0.1384, whereas GPT-6.1-sol reaches 0.1651 using 74.6 million total tokens and 2.40 million output tokens at roughly one-third of the API spend. Similarly, MiniMax-M4 reads 1.43 billion cached tokens for 0.1527 while Qwen4-Max reaches 0.1792 on 122.4 million total tokens at \$69 across all 160 tasks.

Delivery reliability stays near ceiling across every harness, clearing both deterministic gates on 2,068 of 2,080 runs, or 99.4\%, with only 12 empty-directory runs across all 13 systems. Yet 203 runs deliver parseable files while scoring exactly 0.000 on commercial criteria, concentrated in Claude-Sonnet-5.5 with 34 runs, Claude-Opus-5.5 with 32 and Grok-4.7 with 26. Expanding workspace clutter further exposes multi-file synthesis limits: moving from briefs with fewer than 15 files across 118 tasks at a 0.170 pooled mean to 15 or more files across 42 tasks at 0.150 lowers accuracy on 11 of 13 systems, dropping at least 3.2 points on Gemini-4-Carbon, Grok-4.7 and Claude Code while Codex holds flat.

\begin{table}[!ht]
\centering
\caption{Full-suite token consumption, estimated API cost, delivery-gate pass rate, gated zero-score counts and workspace-size sensitivity across all 13 evaluated systems. Token volumes report millions of uncached input, cached read and output tokens across all 160 tasks; Claude Code native logs record prompt-cache writes inside USD billing, leaving uncached input below 0.1M.}\label{tab:app-efficiency}
{\footnotesize\setlength{\tabcolsep}{4pt}\renewcommand{\arraystretch}{1.10}
\begin{tabular*}{\linewidth}{@{\extracolsep{\fill}}lrrrrrrrr@{}}
\toprule
\textbf{System} & \textbf{Input (M)} & \textbf{Cached (M)} & \textbf{Output (M)} & \textbf{Cost (USD)} & \textbf{Gate Pass} & \textbf{Gated 0} & \textbf{$<$15 Files} & \textbf{$\ge$15 Files} \\
\midrule
\rowcolor{cmoshade}\multicolumn{9}{@{}l}{\textbf{Antigravity}} \\
Gemini-4-Carbon & 46.2 & 226.9 & 16.09 & \$552 & 97.5\% & 6 & 0.236 & 0.196 \\
Gemini-4-Neon & 53.0 & 106.1 & 10.48 & \$332 & 100.0\% & 10 & 0.201 & 0.181 \\
\midrule
\rowcolor{cmoshade}\multicolumn{9}{@{}l}{\textbf{Pi}} \\
Qwen4-Max & 21.4 & 94.4 & 6.64 & \$69 & 100.0\% & 7 & 0.185 & 0.162 \\
MiniMax-M4 & 47.7 & 1{,}428.4 & 19.35 & \$170 & 100.0\% & 11 & 0.159 & 0.136 \\
GLM-5.4 & 57.7 & 199.1 & 8.90 & \$161 & 99.4\% & 15 & 0.155 & 0.131 \\
Kimi-K3.1-pro & 24.3 & 166.6 & 7.81 & \$160 & 99.4\% & 12 & 0.148 & 0.147 \\
DeepSeek-V4.1-flash & 354.4 & 1{,}801.0 & 31.31 & \$155 & 100.0\% & 12 & 0.145 & 0.120 \\
Grok-4.7 & 71.7 & 170.0 & 12.45 & \$303 & 96.9\% & 26 & 0.140 & 0.092 \\
\midrule
\rowcolor{cmoshade}\multicolumn{9}{@{}l}{\textbf{Codex}} \\
GPT-6.1-sol & 11.7 & 60.5 & 2.40 & \$53 & 100.0\% & 11 & 0.160 & 0.179 \\
GPT-6.2-Astra & 8.0 & 19.7 & 0.97 & \$111 & 100.0\% & 15 & 0.159 & 0.163 \\
GPT-6.2-sol & 13.7 & 36.4 & 1.67 & \$48 & 100.0\% & 12 & 0.154 & 0.150 \\
\midrule
\rowcolor{cmoshade}\multicolumn{9}{@{}l}{\textbf{Claude Code}} \\
Claude-Opus-5.5 & $<$0.1 & 211.8 & 6.52 & \$294 & 99.4\% & 32 & 0.198 & 0.166 \\
Claude-Sonnet-5.5 & $<$0.1 & 570.4 & 11.34 & \$272 & 100.0\% & 34 & 0.166 & 0.126 \\
\midrule
\textit{Pooled / 13-System Mean} & \textit{54.6} & \textit{391.6} & \textit{10.46} & \textit{\$206} & \textit{99.4\%} & \textit{203 total} & \textit{0.170} & \textit{0.150} \\
\bottomrule
\end{tabular*}}
\end{table}

\subsection{Cohort Breakdown}
\label{app:cohorts}
Table~\ref{tab:app-cohorts} reports the complete numerical breakdown underlying Section~\ref{sec:diagnostics} and Figures~\ref{fig:pareto}(B) and~\ref{fig:ecosystem}(A) across three orthogonal slices: campaign lifecycle stages, platform market cohorts and substantive criterion check groups. Across lifecycle stages, post-campaign measurement tasks yield the highest pooled mean at 0.185 compared with 0.158 pre-campaign and 0.160 in-campaign, reflecting clearer numerical ground truth inside completed campaign logs than in open-ended pre-launch planning. On Claude Code, this gap widens sharply as Claude-Opus-5.5 and Claude-Sonnet-5.5 drop by more than seven points from post-campaign reviews to in-campaign execution.

Across market cohorts, every system scores higher on the 50 international single-platform briefs at a 0.200 pooled mean than on either the 80 China single-platform briefs at 0.148 or the 30 cross-platform briefs at 0.148. Within the four substantive check groups, platform rules record the lowest pass rate on every evaluated system without exception, ranging from 6.1\% on DeepSeek-V4.1-flash and GPT-6.2-Astra up to 15.2\% on Claude-Opus-5.5 across all 132 compliance criteria.

\begin{table}[!ht]
\centering
\caption{Performance across campaign stages, platform market cohorts and four substantive check groups for all 13 systems. Stage and market columns report mean task scores on $[0,1]$; check groups report pass rates across 3,352 binary criteria.}\label{tab:app-cohorts}
{\footnotesize\setlength{\tabcolsep}{3.5pt}\renewcommand{\arraystretch}{1.10}
\begin{tabular*}{\linewidth}{@{\extracolsep{\fill}}lccc ccc rrrr@{}}
\toprule
& \multicolumn{3}{c}{\textbf{Campaign Stage}} & \multicolumn{3}{c}{\textbf{Market Cohort}} & \multicolumn{4}{c}{\textbf{Substantive Check Group}} \\
\cmidrule(lr){2-4}\cmidrule(lr){5-7}\cmidrule(l){8-11}
\textbf{System} & Pre & In & Post & Intl. & China & Cross & Numeric & Workflow & Strategic & Platform \\
\textit{Count ($N$)} & \textit{94} & \textit{31} & \textit{35} & \textit{50} & \textit{80} & \textit{30} & \textit{1{,}015} & \textit{722} & \textit{1{,}483} & \textit{132} \\
\midrule
\rowcolor{cmoshade}\multicolumn{11}{@{}l}{\textbf{Antigravity}} \\
Gemini-4-Carbon & \textbf{0.212} & \textbf{0.233} & \textbf{0.257} & \textbf{0.265} & \textbf{0.212} & \textbf{0.196} & \textbf{24.5\%} & \textbf{22.9\%} & \textbf{22.0\%} & 11.4\% \\
Gemini-4-Neon & 0.185 & 0.185 & 0.235 & 0.240 & 0.173 & 0.185 & 22.9\% & 17.3\% & 19.2\% & 12.1\% \\
\midrule
\rowcolor{cmoshade}\multicolumn{11}{@{}l}{\textbf{Pi}} \\
Qwen4-Max & 0.184 & 0.149 & 0.194 & 0.203 & 0.171 & 0.163 & 21.0\% & 19.0\% & 16.2\% & 9.8\% \\
MiniMax-M4 & 0.153 & 0.151 & 0.154 & 0.168 & 0.144 & 0.152 & 18.2\% & 16.3\% & 13.3\% & 8.3\% \\
GLM-5.4 & 0.141 & 0.159 & 0.160 & 0.183 & 0.135 & 0.125 & 17.8\% & 15.0\% & 13.2\% & 9.8\% \\
Kimi-K3.1-pro & 0.142 & 0.150 & 0.163 & 0.177 & 0.133 & 0.138 & 18.8\% & 16.1\% & 12.2\% & 6.8\% \\
DeepSeek-V4.1-flash & 0.134 & 0.137 & 0.151 & 0.166 & 0.126 & 0.125 & 16.9\% & 14.4\% & 12.2\% & 6.1\% \\
Grok-4.7 & 0.124 & 0.116 & 0.145 & 0.159 & 0.108 & 0.124 & 16.1\% & 10.4\% & 12.1\% & 7.6\% \\
\midrule
\rowcolor{cmoshade}\multicolumn{11}{@{}l}{\textbf{Codex}} \\
GPT-6.1-sol & 0.157 & 0.174 & 0.180 & 0.196 & 0.145 & 0.168 & 20.1\% & 16.1\% & 14.8\% & 11.4\% \\
GPT-6.2-Astra & 0.150 & 0.175 & 0.176 & 0.200 & 0.142 & 0.144 & 20.5\% & 15.4\% & 14.3\% & 6.1\% \\
GPT-6.2-sol & 0.140 & 0.175 & 0.168 & 0.190 & 0.137 & 0.134 & 19.2\% & 13.2\% & 14.2\% & 8.3\% \\
\midrule
\rowcolor{cmoshade}\multicolumn{11}{@{}l}{\textbf{Claude Code}} \\
Claude-Opus-5.5 & 0.185 & 0.157 & 0.229 & 0.244 & 0.169 & 0.152 & 21.3\% & 19.0\% & 17.6\% & \textbf{15.2\%} \\
Claude-Sonnet-5.5 & 0.152 & 0.119 & 0.195 & 0.213 & 0.133 & 0.118 & 17.8\% & 15.4\% & 14.6\% & 9.1\% \\
\midrule
\textit{13-System Mean} & \textit{0.158} & \textit{0.160} & \textit{0.185} & \textit{0.200} & \textit{0.148} & \textit{0.148} & \textit{19.6\%} & \textit{16.2\%} & \textit{15.1\%} & \textit{9.4\%} \\
\bottomrule
\end{tabular*}}
\end{table}

\subsection{Failure Taxonomy Protocol}
\label{app:failures}
To diagnose why readable deliverables fail commercial review, we classify all 36,402 missed criterion verdicts across all 2,080 runs into five mutually exclusive failure classes using the verbatim judge rationales produced during grading. Each missed check receives a single primary label under the following definitions:

\begin{itemize}[leftmargin=1.4em, itemsep=2pt, topsep=2pt]
\item \textbf{Quantitative tie-out (34.0\%):} Missing calculations, arithmetic or tax-base reconciliation errors, dropped budget constraints, misapplied lift denominators or figures copied without cross-file verification.
\item \textbf{Operational workflow (33.3\%):} Omitted execution steps, approval chains, pacing schedules, paid-boost thresholds, creator tiering rules or platform-native operational configurations required for handoff.
\item \textbf{Strategic positioning (23.7\%):} Missing audience segmentation, unsupported brand positioning, weak competitive differentiation or misallocated channel priorities that miss the brief's commercial trade-off.
\item \textbf{Delivery and compliance (6.1\%):} Empty deliverables alongside in-file regulatory breaches such as prohibited copy, missing statutory disclosures, dropped tracking IDs or disallowed off-platform links.
\item \textbf{Over-conservative refusal (3.0\%):} Unwarranted abstention or generic hedging replacing brief-mandated audience targeting, reach commitments or scale-test decisions with blanket disclaimers.
\end{itemize}

\newpage
\begin{table}[!ht]
\centering
\caption{Per-system missed criterion counts across all five mutually exclusive failure classes over the 36,402 failed checks recorded across 2,080 runs. Pooled shares match the proportional failure structure visualized in Figure~\ref{fig:ecosystem}(B).}\label{tab:app-failures}
{\footnotesize\setlength{\tabcolsep}{4pt}\renewcommand{\arraystretch}{1.10}
\begin{tabular*}{\linewidth}{@{\extracolsep{\fill}}lrrrrrr@{}}
\toprule
\textbf{System} & \textbf{Quantitative} & \textbf{Operational} & \textbf{Strategic} & \textbf{Compliance} & \textbf{Refusal} & \textbf{Total Missed} \\
\midrule
\rowcolor{cmoshade}\multicolumn{7}{@{}l}{\textbf{Antigravity}} \\
Gemini-4-Carbon & 928 & 811 & 548 & 226 & 83 & 2{,}596 \\
Gemini-4-Neon & 958 & 863 & 645 & 149 & 79 & 2{,}694 \\
\midrule
\rowcolor{cmoshade}\multicolumn{7}{@{}l}{\textbf{Pi}} \\
Qwen4-Max & 967 & 902 & 638 & 150 & 92 & 2{,}749 \\
MiniMax-M4 & 973 & 985 & 626 & 150 & 107 & 2{,}841 \\
GLM-5.4 & 903 & 999 & 687 & 180 & 85 & 2{,}854 \\
Kimi-K3.1-pro & 972 & 893 & 720 & 170 & 100 & 2{,}855 \\
DeepSeek-V4.1-flash & 974 & 986 & 691 & 157 & 79 & 2{,}887 \\
Grok-4.7 & 922 & 956 & 685 & 250 & 112 & 2{,}925 \\
\midrule
\rowcolor{cmoshade}\multicolumn{7}{@{}l}{\textbf{Codex}} \\
GPT-6.1-sol & 974 & 887 & 688 & 160 & 89 & 2{,}798 \\
GPT-6.2-Astra & 904 & 981 & 713 & 160 & 55 & 2{,}813 \\
GPT-6.2-sol & 905 & 1{,}018 & 721 & 138 & 58 & 2{,}840 \\
\midrule
\rowcolor{cmoshade}\multicolumn{7}{@{}l}{\textbf{Claude Code}} \\
Claude-Opus-5.5 & 962 & 900 & 627 & 162 & 67 & 2{,}718 \\
Claude-Sonnet-5.5 & 1{,}019 & 937 & 639 & 152 & 85 & 2{,}832 \\
\midrule
\textbf{Pooled Total} & \textbf{12{,}361} & \textbf{12{,}118} & \textbf{8{,}628} & \textbf{2{,}204} & \textbf{1{,}091} & \textbf{36{,}402} \\
\textit{Pooled Share} & \textit{34.0\%} & \textit{33.3\%} & \textit{23.7\%} & \textit{6.1\%} & \textit{3.0\%} & \textit{100.0\%} \\
\bottomrule
\end{tabular*}}
\end{table}

Table~\ref{tab:app-failures} presents exact missed-criterion counts for every evaluated system across all five classes. Substantive commercial deficits combining quantitative tie-outs, operational workflow omissions and strategic positioning gaps account for 89.9\% to 92.2\% of all misses on every harness, confirming that harness choice shifts headline scores without altering the core commercial bottleneck across markets, domains and platforms.

\subsection{Per-Task Score Heatmap}
\label{app:heatmap}
\begin{figure}[!p]
\centering
\includegraphics[width=\linewidth]{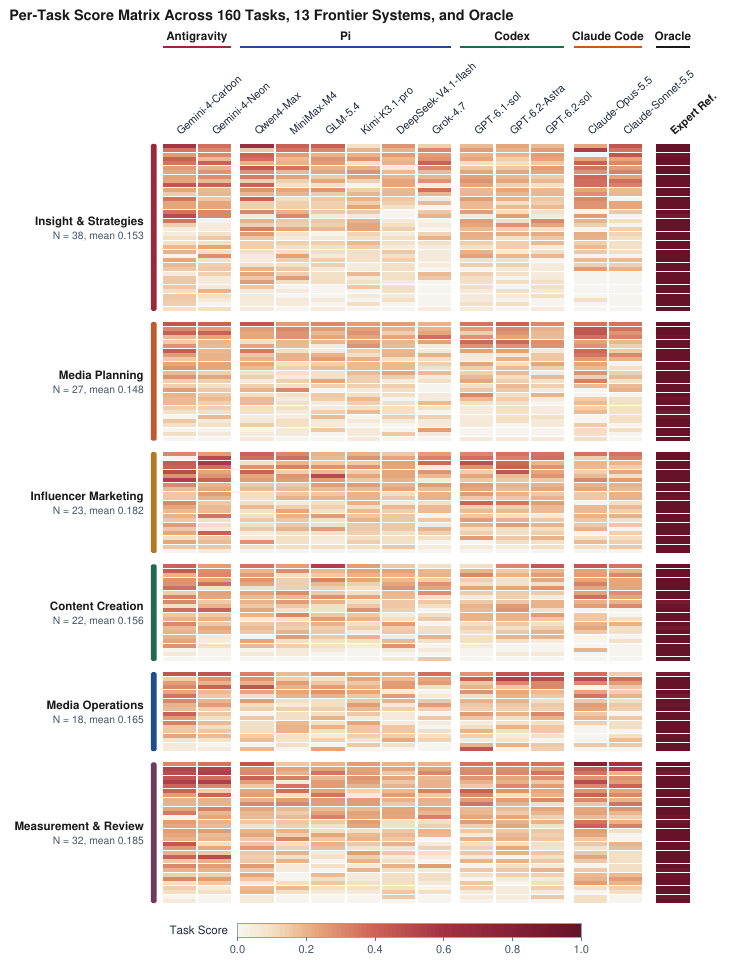}
\caption{Per-task score matrix across all 160 anchored tasks, 13 frontier model--harness systems and the practitioner Oracle reference. Rows are grouped by work domain and sorted by descending 13-system mean score within each domain; columns are grouped by agent harness in leaderboard order, with the rightmost Oracle column verifying the 0.90 to 1.00 expert ceiling.}\label{fig:app-heatmap}
\end{figure}

Figure~\ref{fig:app-heatmap} visualizes individual task scores across the full 160-task corpus for all 13 evaluated model--harness systems alongside the practitioner Oracle reference. Tasks are grouped by the six work domains and ordered by descending 13-system mean within each domain; systems are grouped by agent harness matching Table~\ref{tab:leader}. Across all six domains, no task is unsolvable by frontier systems, yet a wide, uniform score chasm separates every evaluated agent from the dark-burgundy Oracle reference band reaching 0.90 to 1.00 on every single task.

\end{document}